\documentclass[10pt,twocolumn,letterpaper]{article}

\usepackage[pagenumbers]{cvpr}    

\usepackage{xcolor}

\usepackage{caption}
\usepackage{float}
\usepackage{amsthm}
\usepackage{amsmath}
\usepackage{thmtools}
\usepackage{thm-restate}
\theoremstyle{plain}
\newtheorem{proposition}{Proposition}
\usepackage{multirow}
\usepackage{array}
\usepackage{threeparttable}
\usepackage{mathtools}
\usepackage{pifont}
\usepackage{nicematrix}
\usepackage{listings}
\usepackage{tcolorbox}
\newcommand{\cmark}{\ding{51}}
\newcommand{\xmark}{\ding{55}}

\DeclareRobustCommand{\method}{NessFlow\xspace}

\AtEndPreamble{%
  \theoremstyle{definition}
  \newtheorem{definition}{Definition}
  \newtheorem{assumption}{Assumption}
  \crefname{assumption}{Assumption}{Assumptions}
  \Crefname{assumption}{Assumption}{Assumptions}
  \theoremstyle{plain}
  \newtheorem{lemma}{Lemma}
  \crefname{equation}{Eq.}{Eqs.}
  \Crefname{equation}{Eq.}{Eqs.}
  \creflabelformat{equation}{#2(#1)#3}
  \crefrangelabelformat{equation}{#3(#1)#4--#5(#2)#6}

  \crefname{figure}{Figure}{Figures}
  \Crefname{figure}{Figure}{Figures}

  \crefname{table}{Table}{Tables}
  \Crefname{table}{Table}{Tables}

  \crefname{section}{Section}{Sections}
  \Crefname{section}{Section}{Sections}
  \crefname{subsection}{Section}{Sections}
  \Crefname{subsection}{Section}{Sections}

  \crefname{appendix}{Section}{Sections}
  \Crefname{appendix}{Section}{Sections}
  \crefname{subappendix}{Section}{Sections}
  \Crefname{subappendix}{Section}{Sections}
  \crefname{subsubappendix}{Section}{Appendices}
  \Crefname{subsubappendix}{Section}{Appendices}
}

\definecolor{cvprblue}{rgb}{0.21,0.49,0.74}
\usepackage[pagebackref,breaklinks,colorlinks,allcolors=cvprblue]{hyperref}
\def\confName{CVPR}
\def\confYear{2027}

\title{Non-Equilibrium Steady State Flow Model}

\author{%
  \smash{\begin{tabular}{@{}c@{}}
    Zhihao Qian \qquad Huan Wang\\[-1pt]
    {\small\url{https://qzh.im/NessFlow}}\\[-1pt]
    \normalsize Westlake University\\[-1pt]
    \small\texttt{\{qianzhihao,wanghuan\}@westlake.edu.cn}
  \end{tabular}}%
}
  
\begin{document}
\addtocontents{toc}{\protect\setcounter{tocdepth}{-1}}

\twocolumn[{
\renewcommand\twocolumn[1][]{#1}%
\maketitle
\begin{center}
    \centering
    \captionsetup{type=figure}
    \includegraphics[width=\linewidth]{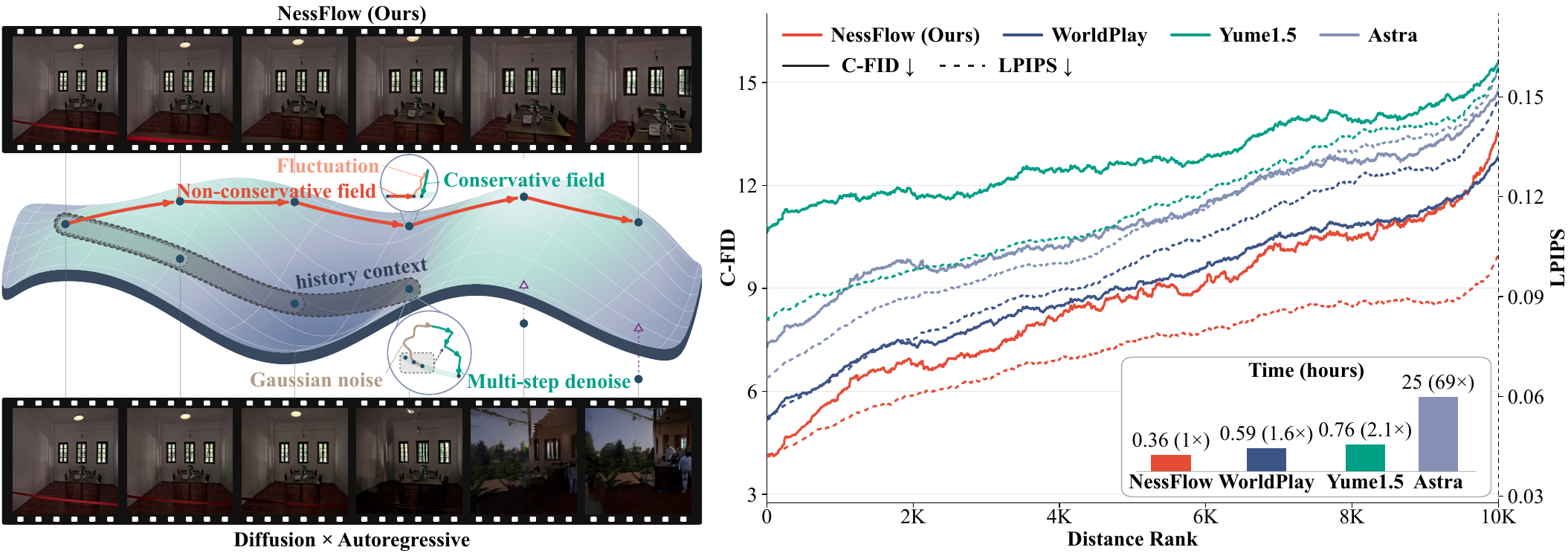}
    \vspace{-5mm}
    \captionof{figure}{\textbf{Left:} We propose the \textbf{Non-Equilibrium Steady State Flow Model (\method)}, a novel generative paradigm grounded in non-equilibrium steady-state thermodynamics. The key principle of NessFlow is preserving the stationary distribution with nonzero probability flow inside. \textbf{Right:} Efficiency and distributional similarity comparison with various generative world models based on \textit{Diffusion $\times$ Autoregressive}. We evaluate the first generated frames across 11K diverse videos, ranking samples by the pixel distance from the initial frame to the ground-truth target frame within a 1K sliding window. Results show that our method surpasses the SOTA methods~\citep{zhu2026astra,mao2026yume1,sun2026worldplay}, achieving $\sim 1.5\times$ speedup over the distillation baseline WorldPlay, and $>10\times$ speedup over the standard baseline Astra.}
    \label{fig: teaser}
\end{center}
}]

\begin{abstract}
We propose the \textbf{Non-Equilibrium Steady State Flow Model (\method)}, a novel generative paradigm motivated by non-equilibrium steady-state thermodynamics. Unlike diffusion-based models, which learn a time-dependent transport between distributions, \method learns a field that preserves a stationary distribution while sustaining a nonzero probability flow. Our method enables generative world modeling without nesting multi-step diffusion sampling within long-horizon autoregressive rollouts. To enable tractable training, we introduce \textbf{\method Matching}, an asymptotic matching criterion for learning \method dynamics from discrete data trajectories. Extensive experiments show that our method achieves state-of-the-art efficiency with competitive trajectory fidelity and visual quality in generative world modeling.
\end{abstract}

\section{Introduction}

A major class of modern generative models has its foundation in continuous dynamical systems. Non-equilibrium thermodynamics underlies these dynamics. Energy-Based Models (EBMs)~\citep{ackley1985learning}, Denoising Diffusion Probabilistic Models (DDPMs)~\citep{ho2020denoising}, and Flow Matching~\citep{liu2023flow, lipman2023flow} have the same core idea: first drawing a sample from noise and then gradually denoising it, which has been well discussed in \cite{lai2025principles} and categorized as diffusion-based models. An obvious feature of diffusion-based models is using this denoising process to realize transportation between distributions. Another major class is autoregressive models, which are based on chain-rule probability factorization and demonstrate remarkable capabilities across multiple domains~\citep{van2016pixel,van2016wavenet,brown2020language}. Based on these developments, recent interactive video world models~\citep{zhu2026astra,mao2026yume1,zheng2026versecrafter,wu2026infinite,sun2026worldplay,wang2026worldcompass,he2026persistent,lillemark2026equilibrium} predominantly follow a nested \textit{Diffusion $\times$ Autoregressive(AR)} paradigm, which couples two dynamical axes: an outer autoregressive loop that rolls out states across physical time, and an inner diffusion loop that iteratively transports samples from a Gaussian prior $p_{\text{noise}}$ to the data distribution $p_{\text{data}}$ at each rollout step. Although effective, diffusion needs multi-step denoising to transport between the input and output distributions, and AR introduces long-horizon context for conditioning, which inherently entails severe computational consumption. Meanwhile, diffusion stochasticity and the inertia of accumulated history can lead to trajectory distortion. Here, trajectory fidelity is mainly evaluated by camera poses, such as extrinsics and intrinsics. 
\begin{figure}
    \centering
    \includegraphics[width=\linewidth]{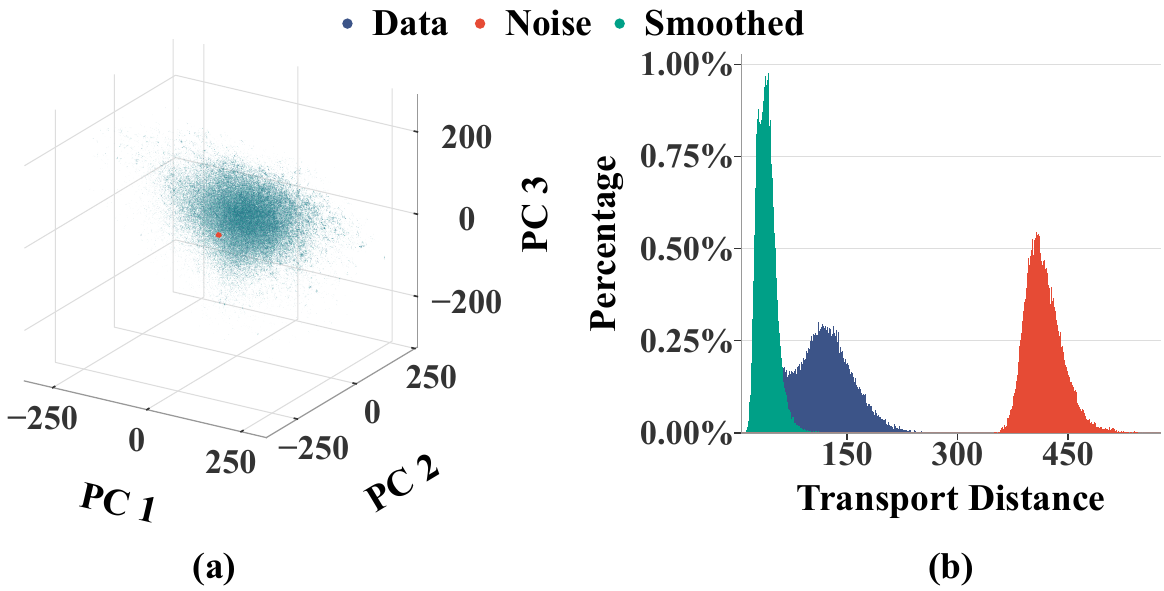}
    \vspace{-5mm}
    \caption{\textbf{Latent distribution alignment and transport distance comparison.} Evaluated on 100K randomly sampled latent frames: \textbf{(a)} Low-dimensional PCA visualization shows a large gap between noise and data distributions, while the smoothed data distribution from the $\psi$ model closely aligns with the data distribution.\linebreak \textbf{(b)} Comparison of data-to-data, smoothed-to-data, and noise-to-data transport distances. The transport distance within the data distribution is significantly smaller than the noise-to-data transport distances, and the $\psi$ model effectively reduces it further.}
    \label{fig:transition distance}
    \vspace{-15pt}
\end{figure}

We make a notable observation: image sequence generation in world models differs significantly from text-to-image (T2V). While T2V typically generates from scratch, a generative world model already possesses a modality-aligned current state; therefore, we ask: \emph{why must there be an initial noise or a gap between the input distribution and output distribution?} If the input data is not the condition to induce the denoising velocity but itself is already in the distribution we want, how can we model the continuous flow dynamics? We consider the following analysis:
\begin{itemize}
    \item Each static frame belongs to the same stationary distribution $p_{\mathrm{data}}$, so the flow should transport within $p_{\mathrm{data}}$.
    \item An ideal world model does not eventually stagnate at a state, so this flow should sustain continuous transport.
    \item The dynamics connecting frames involve rotation, so this flow should possess a rotational component.
\end{itemize}
This indicates that there exists a nonzero and non-conservative flow inside the stationary distribution. 
Taking it a step further, starting from the Hodge decomposition~\citep{Bhatia2013TheHD} of a probability flux, we propose a novel generative model paradigm: \textbf{Non-Equilibrium Steady State Flow Model} (\method). NessFlow dynamics comprises conservative, non-conservative, and stochastic components. Intuitively, the conservative and stochastic components cancel each other out to keep the distribution unchanged, while the non-conservative component drives deterministic dynamics. We provide the formalization of the NESS model in \cref{sec: ness-foundations} of the supplementary materials.

An intractable problem emerges in practical data-driven learning: while the ideal video modality forms a continuous trajectory, actual pixel frames are discrete. To enable the model to learn continuous dynamics from discrete data samples, we propose an asymptotic matching criterion, \textbf{NessFlow Matching}, aiming to unlock a data-scalable framework: higher frame rates enable the model to achieve continuous NessFlow dynamics in the limit.

NessFlow Matching is divided into two stages. As shown in \cref{fig:transition distance}, the transport distance within the data distribution is significantly smaller than the noise-to-data transport distances. In the first stage, we utilize this and train the $\psi$ model to transport the current frame to the next frame via a one-step feed-forward pass as the non-conservative component. We incorporate the residual error from the first stage as the stochastic term required by NessFlow dynamics, whereby the $\psi$ model produces a distribution smoothed by small noise. As shown in \cref{fig:transition distance}, the smoothed distribution already captures a large portion of the principal components while further reducing the distance to the target. Thus, in the second stage, the $\phi$ model learns the conservative component by freezing the $\psi$ model and predicting velocity to remove the small noise. During inference, $\psi$ and $\phi$ are applied alternately to generate frames sequentially.

Our contributions are summarized as follows:
\begin{itemize}
    \item We propose and formalize the \textbf{Non-Equilibrium Steady State Flow Model (NessFlow)}, a novel generative model paradigm that preserves a stationary distribution while sustaining a nonzero probability flow.
    \item We propose \textbf{NessFlow Matching}, an asymptotic matching criterion for learning continuous NessFlow dynamics from discrete data trajectories.
    \item Extensive experiments show that our method achieves SOTA efficiency with competitive trajectory fidelity and visual quality, especially in the co-visible regions.
\end{itemize}

\section{Related Work}
\label{sec: related work}
\subsection{Generative World Models}
As the \textit{Diffusion $\times$ Autoregressive} paradigm requires expensive computation and leads to trajectory distortion, a series of recent works has been devoted to alleviating it. 

To reduce computational consumption, there are mainly two approaches: context compression and diffusion distillation. Yume1.5~\citep{mao2026yume1} compresses history across time, space, and channels (TSCM) to reduce the long-horizon context overhead for denoising conditioning, while using distribution matching distillation (DMD)~\cite{yin2024improved,yin2024one} to distill inner-loop multi-step sampling into few-step sampling. Infinite-World~\citep{wu2026infinite} performs local-to-global temporal compression on the growing history to keep a fixed budget for historical context. WorldPlay~\citep{sun2026worldplay} performs step distillation based on aligning the context between a bidirectional-attention teacher and a causal-attention student (context forcing).

To alleviate trajectory distortion, there are mainly three pathways: weakening historical inertia, enhancing control information, and post-training. Astra~\citep{zhu2026astra} perturbs historical observations with noise during training and utilizes action-free guidance (AFG) during inference. VerseCrafter~\citep{zheng2026versecrafter} leverages static background point clouds and dynamical object Gaussian trajectories to render frame-by-frame control maps, using them to enforce depth-aware 4D geometric control over the diffusion process. WorldPlay~\citep{sun2026worldplay} reindexes the temporal dimension of frame RoPE so that relevant frames from long ago remain close to the current frame in positional encoding. WorldCompass~\citep{wang2026worldcompass} performs RL post-training on WorldPlay, leveraging the diversity of diffusion generation for multi-sample rollouts and rewarding the model to generate video clips that better follow the camera pose. PPMem~\citep{he2026persistent} predicts planar geometry after generating each segment and merges new planes into a global pool; history is retained as persistent 3D planes, utilizing 3D information to improve control precision.

Despite these advances, all the aforementioned methods remain bound to bridge a distributional gap in the inner loop at every outer rollout time. In contrast, \method unifies the orthogonal inner loop and outer temporal rollout.

\subsection{Generative Model with Continuous Dynamics}
The theoretical foundation of our approach stems from continuous generative dynamics. Diffusion and flow-based variants, from DDPM~\citep{ho2020denoising}, RectifiedFlow~\citep{liu2023flow}, Consistency Models~\citep{song2023consistency} to MeanFlow~\citep{geng2026mean,geng2026improved}, have gradually reduced the number of function evaluations from 1000 to 100, and down to 1. Pushing this research line to the boundary yields an important inspiration: we can model a flow field that starts directly within the data distribution and maintains a stationary distribution throughout subsequent motion.

From the perspective of energy-based models (EBMs), there is similar corroboration. DAT-EBM~\citep{yin2026scalable} achieves high-resolution image generation. One point in this method, following RATIO~\citep{augustin2020adversarial}, is that it first samples from the OOD dataset $p_{\mathrm{ood}}$ and then uses projected gradient descent (PGD) to reach the data distribution $p_{\mathrm{data}}$, which yields better results than initialization from Gaussian $p_{\mathrm{noise}}$. It indicates that the gap reduction from $p_{\mathrm{noise}}$ to $p_{\mathrm{ood}}$ is beneficial.  

More recently, additional works have provided corroboration. Flux Matching~\citep{pao2026generative} has discussed the non-conservative field beyond classic diffusion models. It unlocks diverse fields that transport the source distribution to the same target distribution, learning the entire field equal to the log-probability gradient (a conservative field) in a projection sense. Similarly, we have a non-conservative component; however, we decouple the non-conservative and conservative fields, and instead of focusing on tasks that start from a noisy distribution, we focus on the task with dynamics inside the distribution. Conservative Flow~\citep{gal2026conservative} also noted that directly initializing from the target distribution can yield feasible dynamics. However, it tries to eliminate the non-conservative term, which neglects the underlying non-equilibrium steady-state dynamics. Similarly, we also start from the existing data distribution; in contrast, we take the non-conservative term as the primary driving force.

In summary, probability-gradient-based methods are superior for transport between distributions, whereas NessFlow is devoted to the transport within a distribution.

\section{Method}
\label{sec: method}
In this section, we first formalize \method. Then we propose NessFlow Matching, aiming to learn continuous \method dynamics from discrete data trajectories. Finally, we provide the practical neural network design.

\subsection{\method Dynamics}
\label{subsec: Formalization of NessFlow}
\begin{restatable}[NessFlow]{definition}{nessflowdef}
    \label{def: foundations-ness-flow}
Let $\Omega$ be a state space. A \emph{NessFlow} on $\Omega$ is a pair $(p, \mathbf{J})$, where $p> 0$ is a smooth probability density and $\mathbf{J}$ is its probability flux field, satisfying
\begin{tcolorbox}[
width=\linewidth,
colback=black!2,
colframe=black!35,
boxrule=0.5pt,
arc=1mm,
boxsep=0pt,
left=6pt, right=6pt,
top=7pt,bottom=7pt,
before skip=10pt,
after skip=10pt
]
\noindent \textbf{\method} 
\setlength{\abovedisplayskip}{7pt}
\setlength{\abovedisplayshortskip}{7pt}
\setlength{\belowdisplayskip}{0pt}
\setlength{\belowdisplayshortskip}{0pt}
\begin{equation}
    \int_{\Omega}p(x)\,\mathrm{d}x=1,\quad
    \nabla \cdot \mathbf{J}=0,\quad \mathbf{J}\not\equiv 0.
    \label{eq: foundations-ness-conditions}
\end{equation}
\end{tcolorbox}
\noindent The density and flux obey the continuity equation:
\begin{equation}
    \partial_t p+\nabla \cdot \mathbf{J}=0.
    \label{eq: foundayions-continuity}
\end{equation}
Thus $p_t=p$ is the stationary distribution, and the nonzero stationary flux characterizes the non-equilibrium dynamics.
\end{restatable}

\label{subsec:Construction of NessFlow dynamics}

\begin{definition}[\method Dynamics]
\label{def:NessFlow dynamics}
A stochastic differential equation (SDE) on a smooth manifold $\mathcal M$ underlies the NessFlow Dynamics. Given $x \in \mathcal M \subseteq R^d$, the dynamics are defined by
\begin{equation}
    p(x)=\frac{1}{\mathcal Z} \exp\!\left(-\frac{G(x)}{T} \right), \mathcal Z=\int_{\mathcal M}\exp(-\frac{G(x)}{T}),
    \label{eq: ness distribution}
\end{equation}
\begin{equation}
    v_{\mathrm{con}}(x)=-\nabla_xG(x),\label{eq:v_con}
\end{equation}
\begin{equation}
    \mathrm d x_t = \left[v_{\mathrm{con}}(x_t) + v_{\mathrm{non}}(x_t) \right] \mathrm{d}t + \sqrt{2T}\mathrm dW_t,
    \label{eq:latent-ness-sde} 
\end{equation}
where the scalar $G(x)$ denote the conservative field energy, ${\mathcal Z}$ is the normalization constant, $W_t$ is standard Brownian motion, \(T>0\) is the dynamical temperature, $v_{\mathrm{con}}$ is the conservative field and $v_{\mathrm{non}}$ is the non-conservative field. 
\end{definition}

Notably, the equivalent probability flow ODE is
\begin{equation}
    \mathrm{d} x_t = v_{\mathrm{non}}(x_t) \mathrm{d}t.
    \label{eq:latent-ness-ode}
\end{equation}

Compared with \cref{eq:latent-ness-sde}, the PF-ODE format obviously provides a different field velocity in a single-sample observation. 
However, what we care about is the statistical behavior. 
The \cref{eq:latent-ness-sde,eq:latent-ness-ode} generate an exactly equivalent probability flux $\mathbf{J}=pv_{\mathrm{non}}$.
Intuitively, the conservative term $v_{\mathrm{con}}\mathrm dt$ and the stochastic term $\sqrt{2T}\mathrm dW_t$ cancel each other out to keep the distribution unchanged, while the non-conservative term $v_{\mathrm{non}}$ drives deterministic dynamics.

In \cref{sec: ness-foundations} of the supplementary materials, starting from Hodge decomposition~\citep{Bhatia2013TheHD} to probability flux, we formalize the foundation of NessFlow in detail.

\begin{figure}[t]
    \centering
    \includegraphics[width=\linewidth]{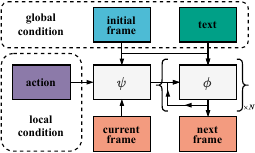}
    \vspace{-5mm}
    \caption{\textbf{Pipeline of NessFlow Matching}. $\psi$ performs a one-step forward pass to capture the non-conservative component, while its residual error (small noise) is the stochastic component. The $\phi$ model, as the conservative component, then removes the small noise. The typical value of $N$ is from 1 to 4.}
    \label{fig:pipeline.}
    \vspace{-11pt}
\end{figure}
\subsection{NessFlow Matching}
\label{sec: nessflow matching}
Modern machine learning is predominantly data-driven. NessFlow models all points along each trajectory within the same stationary distribution; as trajectories connect data points and provide directionality, inherent data transport induces the non-conservative field for model learning. 

\subsubsection{Asymptotic Matching Criterion}
We fit a vector field $f_{\theta}: \mathbb{R}^D \to \mathbb{R}^D$ to the target transport $\mathrm{d} x$ ($\Delta x$ as $\Delta t \to 0$, provided by a higher frame rate video). We seek to satisfy the asymptotic matching criterion:
\newcommand{\nessflowmatchingbox}[1]{\begin{tcolorbox}[
width=\linewidth,
colback=black!2,
colframe=black!35,
boxrule=0.5pt,
arc=1mm,
boxsep=0pt,
left=6pt, right=6pt,
top=7pt,bottom=7pt,
before skip=10pt,
after skip=10pt
]
\noindent \textbf{\method Matching} 
\setlength{\abovedisplayskip}{7pt}
\setlength{\abovedisplayshortskip}{7pt}
\setlength{\belowdisplayskip}{0pt}
\setlength{\belowdisplayshortskip}{0pt}
\begin{equation}
    #1
    \lim_{\Delta t\to 0}\frac{f_{\theta}-(v_\mathrm{non}+v_\mathrm{con}) \Delta t-\sqrt{2T\Delta t}\epsilon}{\Delta t}=0,
\end{equation}
\end{tcolorbox}}
\nessflowmatchingbox{\label{eq: nessflow matching}}

\noindent where $v_\mathrm{non}$ and $v_\mathrm{con}$ are components in \cref{eq:latent-ness-sde}, $T$ is the dynamical temperature and $\epsilon \sim \mathcal{N}(0, I)$. To satisfy this criterion, we train the non-conservative and conservative branches sequentially in what follows. 
\subsubsection{Training Pipeline}
As shown in \cref{fig:pipeline.}, we decompose the vector field $f_\theta$:
\begin{equation}
    \label{eq: NessFlow transport}
   f_{\theta}=\psi_{\theta_1} + \phi_{\theta_2},
\end{equation}
\noindent where $\psi_{\theta_1}$ is the stochastic non-conservative transport and $\phi_{\theta_2}$ is the conservative transport. There exist two types of conditions: (1) Global Condition $c_{\mathrm{I}}$ conditions the steady state. (2) Local Condition $c_{\mathrm{II}}$ represents the instantaneous stimuli from the environment. It is not compulsory for a specific condition to be $c_{\mathrm{I}}$ or $c_{\mathrm{II}}$. In practice, if we view the different frames in one interactive scene as a distribution in steady state, then $c_{\mathrm{I}}$ needs to be same between frames. In the supplementary materials, we demonstrate that the data distribution could be stationary while $c_{\mathrm{II}}$ varies. 

Intuitively, receiving global and local conditions, the $\psi$ model is first trained to transport between two continuous frames, and then the error introduced by $\psi$ is utilized as the stochastic term needed by NessFlow dynamics. Finally, the $\phi$ model learns to denoise the small noise term, drawing the generated frame back to the global distribution.

\subsubsection{Non-conservative Branch Training}
\noindent Since the video data (e.g., two continuous frames) gives the $\Delta
x_{\mathrm non}$ which is only driven by $v_\mathrm{non}$, we set
\begin{equation}
    \label{eq: Non-conservative transport}
    \psi_{\theta_1}=\Delta x_{\mathrm non} + \sqrt{2T\Delta t}\epsilon,
\end{equation}
\begin{equation}
    \label{eq: Non-conservative term distribution}
    \psi_{\theta_1} \sim \mathcal{N}(\Delta x_{\mathrm non}, 2T\Delta tI).
\end{equation}

\noindent Then the log-likelihood gradient with respect to $\theta$ is:
\begin{equation}
\label{eq: log-likelihood gradient}
     \nabla_{\theta_1}\ln p(\psi_{\theta_1} \mid \Delta x_{\mathrm non}, T\Delta t)= -\nabla_{\theta_1} \frac{1}{4T\Delta t}\|\psi_{\theta_1} - \Delta x_{\mathrm non}\|^2.
\end{equation}
\noindent Maximum likelihood estimation (MLE) thus minimizes:
\begin{equation}
\label{eq: training of NessFlow vnon}
\mathcal{J}_{\mathrm{non}}(\theta_1) = \mathbb{E}_{x \sim p_{\mathrm{data}}} \left[\| \psi_{\theta_1}(x, c_{\mathrm{I}}, c_{\mathrm{II}})- \Delta x_{\mathrm non}\|^2\right].
\end{equation}
\noindent After converging to $\psi_{\hat{\theta}_1}$ , it is worth noting that $\hat{\theta}_1$ is the optimal parameter $\theta_1^*$ of $\psi$ in an unknown temperature $T$.

\begin{figure}[t]
    \centering
    \includegraphics[width=\linewidth]{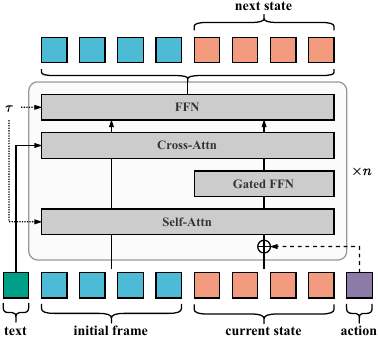}
    \vspace{-5mm}
    \caption{\textbf{Architecture of $\psi$ and $\phi$ networks.} A standard Gated FFN is included as a general-purpose module to increase parameter capacity, while the remaining components are inherited from Wan2.1-T2V-1.3B~\citep{wan2.1}. We only inject actions into the $\psi$ model; meanwhile, we only inject the time condition $\tau$ into the $\phi$ model.}
    \label{fig:Architecture of psi and phi networks.}
    \vspace{-13pt}
\end{figure}

\subsubsection{Conservative Branch Training}
\noindent Since $\Delta x_{\mathrm non}=v_\mathrm{non}\Delta t + o(\Delta t)$, with frozen $\hat{\theta}_1$, we have:
\begin{equation}
    \label{eq: lim equation 2}
    \lim_{\Delta t\to 0}\frac{f_{\theta}-\Delta x}{\Delta t}=
    \lim_{\Delta t\to 0}\frac{\phi_{\theta_2}-v_\mathrm{con} \Delta t }{\Delta t}.
\end{equation}
For asymptotic matching in \cref{eq: nessflow matching}, we demonstrate $\phi_{\theta_2}-v_\mathrm{con} \Delta t$ is $o(\Delta t)$ \textbf{after optimal training}:
\begin{equation}
\label{eq: training of NessFlow vcon}
\begin{aligned}
\mathcal{J}_{\mathrm{con}}(\theta_2) = \mathbb{E}_{x ,\zeta, \tau}\Big[&\| u_{\theta_2}(x+(1-\tau)\zeta,\tau, c_{\mathrm{I}})+\zeta\|^2] ,
\end{aligned}
\end{equation}
where the linear interpolation $x_\tau=x+(1-\tau)\zeta,\tau\sim\mathcal{U}[0,1]$, and $\zeta\sim \mathcal{N}(0, 2T\Delta t I)$. Then $\phi_{\theta _2}$ is defined as
\begin{equation}
    \phi_{\theta_2}(x, c_{\mathrm{I}})\coloneqq\int_0^1u_{\theta_2}(x_\tau,\tau,c_{\mathrm I}) \mathrm d\tau.
    \label{eq: con-flow-transport}
\end{equation}
Although the real temperature $T$ is unknown, $\psi_{\hat{\theta}_1}$ is an ideal noise generator (we observe that the central $95\%$ residuals have relatively strong normality, as shown in \cref{fig: qq_frame_rate}(a)):
\begin{equation}
    \label{eq: ideal noise generator}
    \psi_{\hat{\theta}_1} -\Delta x_{\mathrm{non}}\sim \mathcal{N}(0, 2T\Delta t I).
\end{equation}
Additionally, one-step midpoint integration satisfies the asymptotic matching target:
\begin{equation}
        \phi_{\theta_2^*}^{\mathrm{mid}}(x, c_{\mathrm I})=u_{\theta_2^*}(\widetilde x_{0.5},0.5,c_{\mathrm I})=-\nabla_xG(x, c_{\mathrm I})\Delta t+o(\Delta t).
\end{equation}

In practice, the classifier-free guidance (CFG)~\citep{ho2022classifier}, scaling integration steps, and advanced solvers like UniPC~\citep{zhao2023unipc} might all be beneficial. We provide more details in \cref{sec: nessflow matching} of the supplementary material.

\subsection{Network Architecture}
As shown in \cref{fig:Architecture of psi and phi networks.}, we use Wan2.1-T2V-1.3B~\citep{wan2.1} as the base model and inherit the DiT layer structure from it. To increase model capacity, we add a standard Gated FFN:
\begin{equation}
    \label{eq: gated ffn}
    \operatorname{Gated FFN}(x)=x+g_{\mathrm{ffn}}\odot \operatorname{SwiGLU}\left(\operatorname{RMSNorm}(x) \right).
\end{equation}
We align signals across modalities into tokens with the same model dimension of 1536D. For text tokens describing the scene, we use umt-XXL~\citep{chung2023unimax} and truncate each sentence to a maximum of 512 tokens with 4096D, then project them to 1536D via the MLP frozen from the base model:
\begin{equation}
    \text{token}_{\mathrm{text}}=\operatorname{Linear}(\operatorname{GELU}(\operatorname{Linear}(\cdot))).
    \label{eq: text token}
\end{equation}
For action tokens guiding camera poses, unlike some other baselines (\cref{tab:action signal types}) that rely on rich signals, we only use camera extrinsics. First, we convert camera extrinsics from various formats into equivalent 12D vectors in the OpenCV camera-to-world (c2w) convention, where $R$ and $\mathbf{p}$ denote the rotation matrix and position, respectively. Then, we utilize the $4\times$ temporal compression in Wan2.1-T2V-1.3B, where every 4-pixel frame corresponds to 1 latent frame. Finally, we compute the difference between camera extrinsics for every 4-pixel frame $i$ 
to obtain the 12D action:
\begin{equation}
\mathbf{a}_i=\left[R_iR_{i-1}^\top \mid \mathbf{p}_i-\mathbf{p}_{i-1}\right],
\end{equation}
A shared trainable linear layer first lifts it to 32D, and a layer-specific trainable linear layer then projects it to 1536D to obtain the action token for each transformer layer:
\begin{equation}
    \text{token}_{\mathrm{action, layer}}=\operatorname{Linear_{layer}}(\operatorname{Linear}(\cdot)).
    \label{eq: action token}
\end{equation}
As shown in \cref{fig:pipeline.,fig:Architecture of psi and phi networks.}, we tokenize the current frame as the current state for $\psi$, then use one-step feed-forward of $\psi$ to produce the current state required by $\phi$. After aligning all modalities to 1536D tokens, we apply 3D RoPE to the initial frame (time index 0) and current state (time index 1) tokens, and directly add the action to the current state in $\psi$. Details on the trainable parameters are provided in \cref{tab: comparison with different training stage-supp}.


\section{Experiments}
\label{sec: experiments}
\begin{figure*}[ht]
    \centering
    \includegraphics[width=\linewidth]{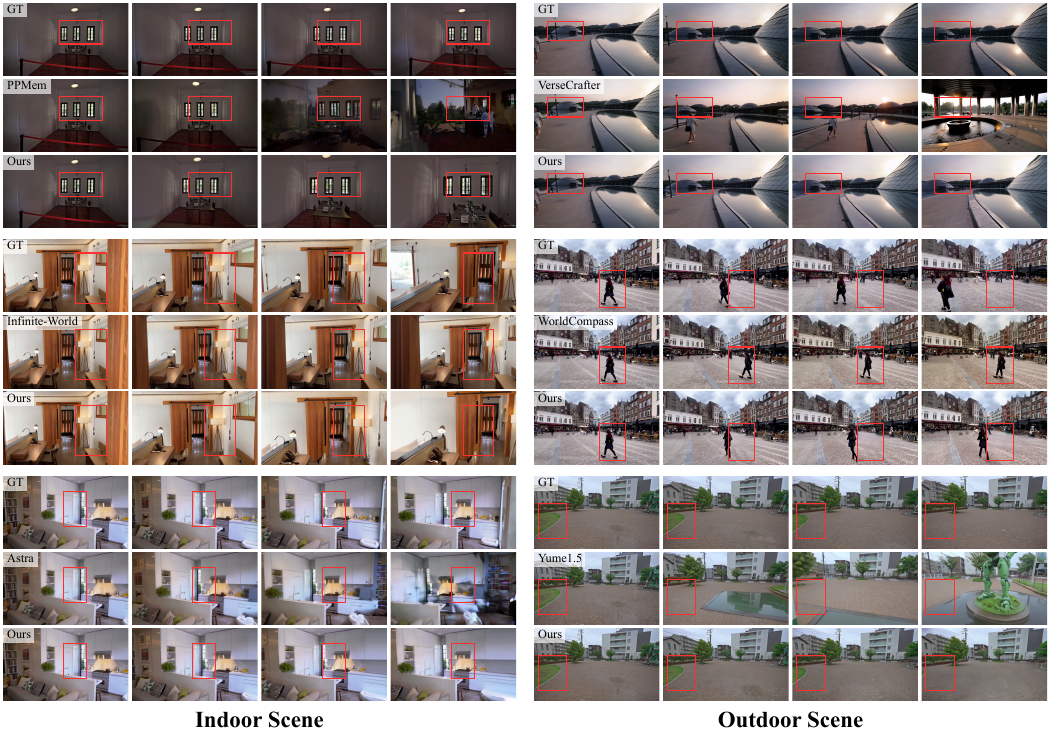}
    \vspace{-5mm}
    \caption{\textbf{Qualitative comparison across indoor and outdoor scenes on Sekai and SpatialVID.} Compared with multiple state-of-the-art baselines in diverse scenes, our \method achieves competitive trajectory fidelity, which is mainly reflected in two aspects: (1) Our method does not exhibit sudden visual hallucinations, which are hard to avoid in diffusion-based method. (2) Our method follows camera control more faithfully, whether keeping the frame stationary or performing fine-grained camera control.}
    \label{fig: qualitative comparison.}
    \vspace{-10pt}
\end{figure*}
\begin{table*}[t]
\caption{\textbf{Quantitative comparison of efficiency and trajectory fidelity across different methods on Sekai and SpatialVID.}
     All methods generate videos at a resolution of 480$\times$832.
     GenFPS measures the experimentally generated frames per second on a single RTX 5090 with FlashAttention-4~\citep{zadouri2026flashattention}.
     TFLOPS measures the theoretical computational cost to generate a frame.
        GT Recon represents the ground-truth reconstruction with $4\times$ temporal compression factor using VAE from Wan2.1-T2V-1.3B~\citep{wan2.1}.
     As videos get longer, our FLOPs advantage grows.
    Best results are shown in \textbf{bold}, and second-best results are \underline{underlined}.}
    \centering
    \setlength{\tabcolsep}{13.8pt}
    \renewcommand{\arraystretch}{1.15}
    \begin{tabular}{lcccccc}
    \toprule
    Method & TFLOPs $\downarrow$ & GenFPS $\uparrow$ & FDA $\uparrow$ & ATE $\downarrow$ & RotErr $\downarrow$ & TransErr $\downarrow$ \\
    \midrule
     GT Recon &5.5&9.034& 0.893& 0.009&0.264& 0.142\\
     \midrule
    Astra~\citep{zhu2026astra}          & 292.3&0.438& 0.394&\underline{0.036}& 2.478&1.505 \\
    Yume1.5~\citep{mao2026yume1}          & 18.7& 3.440& 0.546& 0.039& 4.272& 0.530\\
    VerseCrafter~\citep{zheng2026versecrafter}          &2746.9&0.063 & 0.704& 0.039 &0.853&0.440\\
    Infinite-World~\citep{wu2026infinite}          & 453.8& 0.335& 0.500& 0.042& 2.438&1.959 \\
    WorldPlay-5B-D~\citep{sun2026worldplay}& \underline{18.6}& \underline{5.316}& 0.512& 0.045& 2.048& 0.582\\
 WorldPlay-8B-D~\citep{sun2026worldplay}& 106.1& 1.283& 0.353&  0.044& 2.072&0.780\\
 WorldPlay-8B~\citep{sun2026worldplay}& 1463.7& 0.106& 0.372& 0.054& 2.486&2.071\\
    WorldCompass~\citep{wang2026worldcompass}          & 1189.1& 0.130& 0.328& 0.051& 1.811& 0.970\\
    PPMem~\citep{he2026persistent}   & 777.4& 0.196& 0.705& 0.048& \underline{0.372}& \underline{0.425}\\
    PPMem~\textsuperscript{*}~\citep{he2026persistent}   & 1330.6& 0.124& \underline{0.745}& 0.044& \textbf{0.334}& 0.467\\
    \midrule
 \method~(Ours)&\textbf{11.9}& \textbf{7.097}& \textbf{0.853}&\textbf{0.020} &0.484 &\textbf{0.090}\\
 \bottomrule
    \end{tabular}
    \vspace{-5pt}
    \label{tab: results_efficiency_fidelity}
\end{table*}

\subsection{Datasets}
\label{sec:datasets}
We resize and center-crop videos to $480 \times 832$. To match VAE's $4 \times$ temporal compression, for Sekai~\citep{li2025sekai}, we compute actions from camera poses four frames apart. For SpatialVID~\citep{wang2026spatialvid}, we discard frames after the last frame with a pose annotation, retaining the annotated endpoint. We then uniformly resample the retained sequence and compute actions from contiguous poses. Finally, we obtain 402,413 videos from Sekai and SpatialVID. After reserving 100 videos for evaluation, 402,313 videos remain for training: 42,069 from Sekai and 360,244 from SpatialVID. Retaining up to 32 latent frames per video yields approximately 11.56M camera-conditioned latent transitions.

\subsection{Configurations}
Training takes $\sim$4 days on $8\times 80$ GB H100 GPUs. The stage-1 $\psi$ and stage-2 $\phi$ models are sequentially trained for 1 epoch (360K steps each) on the full dataset using AdamW Optimizer~\citep{kingma2015adam,loshchilov2019decoupled} ($\text{lr}=10^{-4}$, $\beta=(0.9,0.95)$, weight decay $0.01$). Cosine annealing is applied for the last 25K steps, where EMA (decay $0.9995$) is also enabled for $\psi$. Inference and evaluation are conducted on $8\times 32$ GB 5090 GPUs, adapting all methods to FlashAttention-4~\citep{zadouri2026flashattention}.

\subsection{Metrics}
To fairly and robustly evaluate generative world models, we propose the \textbf{Ness-Bench} evaluation protocol. 
We evaluate \textbf{efficiency} from both theoretical and experimental perspectives. Trillion Floating-Point Operations (TFLOPs) measure the theoretical computational cost of generating a pixel frame. Generated Frames per Second (GenFPS) measures how many pixel frames could be generated per second on consumer-grade GPUs. 
To comprehensively and rigorously assess \textbf{trajectory fidelity}, evaluating the capability to generate videos with accurate camera poses, we tailor a set of well-defined metrics. Firstly, we use RAFT~\citep{teed2020raft}, VGGT~\citep{wang2025vggt}, and MegaSaM~\citep{li2025megasam} with UniDepth~\citep{Piccinelli2024UniDepthUM, Piccinelli2025UniDepthV2UM} to label generated videos. Then apply four metrics: Flow Direction Alignment (FDA), Absolute Trajectory Error (ATE), Rotation Error (RotErr), and Translation Error (TransErr). 
Since generative world modeling is inherently distributional rather than a one-to-one reconstruction task, we measure \textbf{visual and perceptual quality} at three levels: (1) For pixel-level metrics, we use Peak Signal-to-Noise Ratio (PSNR) and Structural Similarity Index Measure (SSIM)~\citep{Wang2004ImageQA} to assess video fidelity. (2) For representation-level metrics, we use Learned Perceptual Image Patch Similarity (LPIPS)~\citep{Zhang2018TheUE} and Clean Fr\'{e}chet Inception Distance (Clean-FID)~\citep{heusel2017gans,parmar2022aliased} to assess perceptual and distributional similarity. (3) For model-level metrics, we use VBench~\citep{huang2024vbench} to assess the Subject Consistency (SC), Background Consistency (BC), Motion Smoothness (MS), Aesthetic Quality (AQ), and Imaging Quality (IQ). We illustrate the definitions in detail in \cref{sec: ness-bench} of the supplementary materials.

\begin{table*}[t]
\caption{\textbf{Quantitative comparison of visual and perceptual quality across different methods on Sekai and SpatialVID.}
    The pixel-level metrics PSNR and SSIM, as well as the representation-level metrics LPIPS and Clean-FID (C-FID), require ground-truth videos. In contrast, the model-level metrics Subject Consistency (SC), Background Consistency (BC), Motion Smoothness (MS), Aesthetic Quality (AQ), and Imaging Quality (IQ), computed using VBench~\citep{huang2024vbench}, do not require ground-truth videos.
     All methods generate videos at a resolution of 480$\times$832.
    Best results are shown in \textbf{bold}, and second-best results are \underline{underlined}. GT Recon represents the ground-truth reconstruction with $4\times$ temporal compression factor using VAE from Wan2.1-T2V-1.3B~\citep{wan2.1}. Constrained by the latent-space compression base model, even the metrics directly from ground-truth reconstruction fail to achieve the highest score on any VBench metric; \emph{therefore, not achieving the highest scores on VBench metrics should not be regarded as a limitation.}}
     \label{tab: Quantitative comparison of visual and perceptual quality across different methods on Sekai and SpatialVID}
    \centering
    \setlength{\tabcolsep}{8.6pt} 
    \renewcommand{\arraystretch}{1.15}
    \begin{NiceTabular}{lcccc|ccccc}
    \toprule
    Method &PSNR$\uparrow$
 &SSIM$\uparrow$ 
 &LPIPS$\downarrow$ 
&C-FID$\downarrow$& SC$\uparrow$& BC$\uparrow$& MS$\uparrow$& AQ$\uparrow$& IQ$\uparrow$\\
    \midrule
    GT Recon     &30.978
 &0.916 
 &0.034 
&1.111 & 0.947 & 0.928 & 0.988& 0.554& 0.705\\
\midrule
    Astra~\citep{zhu2026astra}           &13.930
 &0.413 
 &0.488 
&36.411 &0.940&0.911&0.986&0.535&0.677\\

    Yume1.5~\citep{mao2026yume1}           &13.713
 &0.415 
 &0.502 
&41.518 &0.909 & 0.904&0.983 & 0.521&0.686 \\
    VerseCrafter~\citep{zheng2026versecrafter}           &15.026
 &0.448 
 &\underline{0.385}&33.845& 0.953& 0.928& 0.990& 0.554& 0.716\\
    Infinite-World~\citep{wu2026infinite}           &14.442
 &0.419
 &0.434 
&34.639 &0.955& 0.923&0.990& 0.549&0.717 \\
    WorldPlay-5B-D~\citep{sun2026worldplay}&13.989
 &0.398
 &0.465 
&37.989 &0.941 & 0.913&0.976 &0.541 & \textbf{0.721}\\
 WorldPlay-8B-D~\citep{sun2026worldplay}& 15.082& 0.450& 0.412& 37.486& \textbf{0.977}& \textbf{0.953}& \textbf{0.994}& \textbf{0.571}&0.704\\
 WorldPlay-8B~\citep{sun2026worldplay}&14.756 & 0.445& 0.446& 34.531&  0.950& \underline{0.932}& \underline{0.991}&0.560 &0.687\\
    WorldCompass~\citep{wang2026worldcompass}           &14.380
 &0.418
 &0.440 
&\underline{33.045}& \underline{0.960}&0.931& 0.989& \underline{0.567}& \underline{0.720}\\
    PPMem~\citep{he2026persistent}    &15.235
 &0.460
 &0.413 
&36.954 & 0.938& 0.917& 0.985& 0.518& 0.650\\
    PPMem~\textsuperscript{*}~\citep{he2026persistent}    &\underline{15.559}
 &\underline{0.469}
 &0.396 
& 35.934 & 0.951& 0.921& 0.988& 0.527& 0.670\\
    \midrule
 \method~(Ours)& \textbf{17.557} &\textbf{0.527}&\textbf{0.319}&\textbf{31.174}& 0.935&0.921&0.987&0.541&0.697\\
 \bottomrule
    \end{NiceTabular}
    \vspace{-15pt}
\end{table*}
\begin{table*}[h]
\caption{\textbf{Ablation study.}
     All variants generate videos at a resolution of $480\times832$. All variants are trained for 360K optimization steps.
1\textsuperscript{st} Frame denotes initial frame conditioning in the $\phi$ model.
     Int Mode denotes the different integration method used by the $\phi$ model.
     Clean-FID (C-FID) evaluates the distribution gap between generated frames and ground truth frames.
    Best results are shown in \textbf{bold}, and second-best results are \underline{underlined}.
    We observe: (1) $\psi$ alone achieves good trajectory fidelity, confirming that the non-conservative term provides the main direction in \method. (2) The one-step midpoint integration outperforms the corresponding two-step Euler integration. (3) The significant drop in C-FID shows that the $\phi$ model and the one-step midpoint integration effectively maintain the stationary distribution. }
    \centering
    \setlength{\tabcolsep}{5.6pt}
    \renewcommand{\arraystretch}{1.15}
    \begin{tabular}{ccccccccccll}
    \toprule
         $\phi$ model&1\textsuperscript{st} Frame &Int Mode & RotErr $\downarrow$&TransErr $\downarrow$&LPIPS$\downarrow$ 
 &C-FID$\downarrow$ & SC$\uparrow$& BC$\uparrow$& MS$\uparrow$& AQ$\uparrow$& IQ$\uparrow$\\
 \midrule
 \xmark& - &- & \underline{0.444}&0.180& 0.369& 63.356&0.909& 0.903& \textbf{0.989}& 0.510&0.586\\
 \cmark& \xmark & euler$\times 2$ & \textbf{0.439}&\underline{0.173}& 0.328& 41.266&0.928& 0.915& \underline{0.988}& 0.528&0.651\\
 \cmark& \xmark &mid$\times 1$ & 0.468& 0.327& \textbf{0.309}& \underline{32.270}&\textbf{0.937}& \textbf{0.923}& \underline{0.988}& \underline{0.539}&\underline{0.686}\\
 \cmark& \cmark & euler$\times 2$ & 0.525&0.225& 0.327& 35.287&0.933& 0.918& 0.987& 0.537&0.682\\
 \cmark& \cmark &mid$\times 1$ & 0.484&\textbf{0.090}& \underline{0.319}& \textbf{31.174}&\underline{0.935}& \underline{0.921}& 0.987& \textbf{0.541}&\textbf{0.697}\\
 \bottomrule
    \end{tabular}
    \label{tab: Ablation studies}
   \vspace{-10pt}
\end{table*}
\subsection{Real-world Interactive Scene}
We conduct experimental evaluations in challenging real-world interactive scenes, where the model takes an initial frame and a scene description text, receiving varying actions to generate camera-controlled videos. 
All methods generate videos at a resolution of 480$\times$832 at 20 FPS, with a maximum of 96 frames per video. 
For a comprehensive and fair comparison, we first compare our method with seven state-of-the-art methods~\citep{zhu2026astra,mao2026yume1,zheng2026versecrafter,wu2026infinite,sun2026worldplay,wang2026worldcompass,he2026persistent}. 
Additionally, for WorldPlay~\citep{sun2026worldplay}, we compare all of its open-source variants, including the distilled version. 
While other methods natively support 480$\times$832 resolution, for PPMem~\citep{he2026persistent}, we generate videos at both the adapted 480$\times$832 resolution and its native resolution (denoted as PPMem\textsuperscript{*}).

Quantitatively, as shown in \cref{tab: results_efficiency_fidelity}, our method shows a significant advantage in efficiency. 
Even for methods with post-training distillation (e.g., WorldPlay-5B-D), their theoretical computational cost is 56\% higher than ours, and in terms of empirical generation speed, our method achieves a 15--70 $\times$ speedup over most methods.
In terms of trajectory fidelity, our method achieves first place on all metrics except RotErr.
As shown in \cref{tab: Quantitative comparison of visual and perceptual quality across different methods on Sekai and SpatialVID}, we achieve first place on all metrics requiring ground truth, which again confirms that our method more faithfully follows the real world. 
\begin{figure}
    \centering
    \includegraphics[width=1\linewidth]{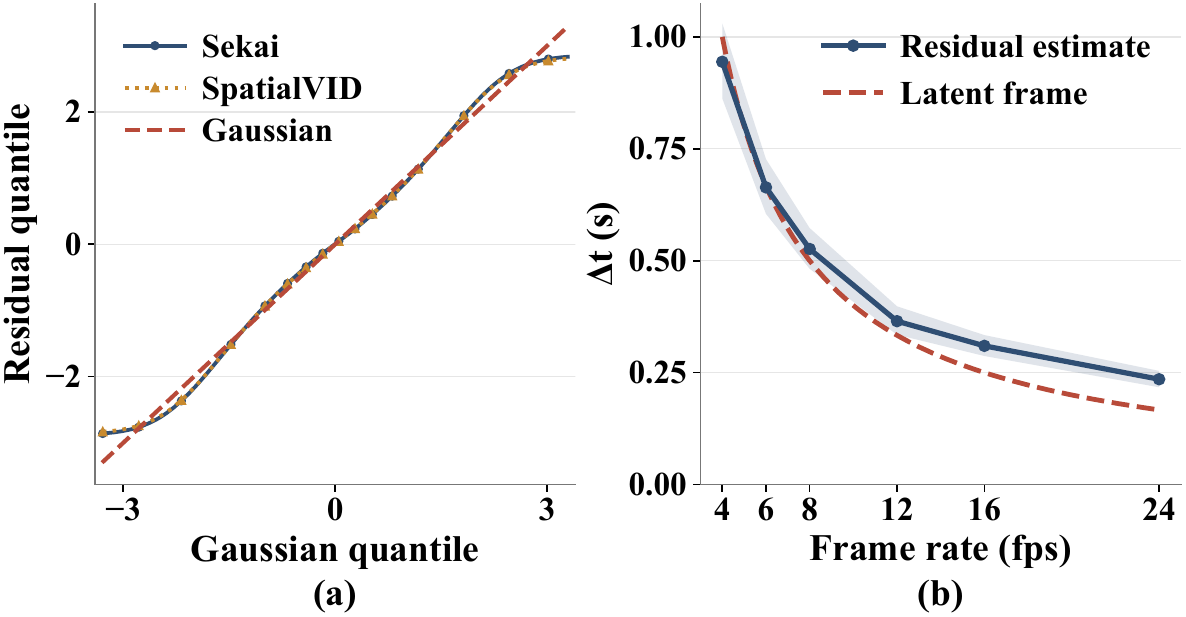}
    \vspace{-20pt}
    \caption{\textbf{Gaussian Q--Q plots of residual coordinates and $\Delta t$ versus fps.} (a) Q--Q plots of the central $95\%$ $\psi$ residual coordinates, showing relatively strong normality. (b) Estimated $\Delta t$ using global MLE $T$. The dashed curve shows the physical interval; shading denotes the $95\%$ confidence interval. The aligned trend echoes the philosophy: data scaling for asymptotic matching.}
    \vspace{-19pt}
    \label{fig: qq_frame_rate}
\end{figure}

Qualitatively, as shown in \cref{fig: qualitative comparison.}, we present groups containing indoor and outdoor scenes.
Our method achieves competitive visual quality, especially in co-visible regions. We summarize as follows: 
(1) Our method does not exhibit sudden visual hallucination. It is observed that previous SOTA methods exhibit sudden hallucination in some samples, such as switching to another scene, which is difficult to avoid completely. 
(2) Our method follows camera control more faithfully, whether keeping the frame stationary or performing fine-grained camera control. In non-co-visible regions, our method currently has limitations. Further discussion is in \cref{sec: comparison Details} of the supplementary materials.

Additionally, as shown in \cref{fig: teaser}, across 11K distinct videos, we reveal a general pattern: the closer the current frame is to the next frame, the higher the distributional similarity of the model's generations. The results show that our model trained with NessFlow Matching achieves superior generated distributional similarity. Moreover, the distance between frames can be further reduced through data scaling, demonstrating in \cref{fig: qq_frame_rate}(b) that we first evaluate a global $T$ and then estimate the $\Delta t$ in our dynamics. More details are provided in \cref{sec: further exploration-supp} of the supplementary materials.

\subsection{Ablation Study}
In \cref{sec: method}, we explain that the data trajectories induce the non-conservative field, learned by the $\psi$ model. Meanwhile, the conservative field serves to maintain the stationary distribution, where one-step midpoint integration satisfies our asymptotic matching criterion in \cref{eq: nessflow matching}, learned by the $\phi$ model. For a more robust ablation study, we trained the $\phi$ model on the full dataset both with and without initial frame conditioning. As shown in \cref{tab: Ablation studies}, RotErr and TransErr show that the non-conservative branch $\psi$ alone already achieves good trajectory fidelity, while adding the $\phi$ model and changing the integration method maintain strong results and show no significant correlation with trajectory fidelity. This confirms that the $\psi$ model provides the main direction for generated data. Notably, including the $\phi$ model, with or without the initial frame, significantly lowers C-FID and optimizes VBench-related metrics, with one-step midpoint integration consistently outperforming the corresponding two-step standard Euler integration on both, demonstrating their effectiveness in preserving the stationary distribution and improving visual quality.

\vspace{8pt}

\section{Conclusion}
In this paper, we propose and formalize a novel generative paradigm: \textbf{Non-Equilibrium Steady State Flow Model (\method)}. It reveals a long-overlooked dynamic that preserves the stationary distribution while sustaining a nonzero probability flow. Tailored for data-driven machine learning, we introduce an asymptotic matching criterion: \textbf{NessFlow Matching}. It enables the model to learn continuous dynamics from discrete real-world trajectory data, laying a solid foundation for scaling. Extensive experiments demonstrate that our method achieves SOTA efficiency with competitive trajectory fidelity and visual quality. Beyond this, since the essence of many modern tasks, such as Chain-of-Thought reasoning, lies in traversing data trajectories, we believe NessFlow holds great promise for future work.

\clearpage
\section{LLM Usage Statement}
ChatGPT (OpenAI) and Gemini (Google) were used as assistive tools for manuscript polishing, code implementation, figure plotting, and mathematical formula checking, with all generated outputs verified by the authors.
{
    \small
    \bibliographystyle{ieeenat_fullname}
    \bibliography{zhihao}
}
\clearpage

\clearpage
\onecolumn
\setcounter{page}{1}

\begin{center}
  \Large
  \textbf{\thetitle}\\
  \vspace{0.5em}Supplementary Material \\
\end{center}
\vspace{1.2em}

\noindent\textbf{Overview.}
We further investigate and elaborate on \method.
In \cref{sec: ness-foundations}, we propose \method as a novel generative paradigm: (1) the formalization of \method; (2) the development of the NESS Models foundations; (3) the relevant proofs.\linebreak In \cref{sec: nessflow matching}, we introduce NessFlow Matching as an asymptotic matching criterion: (1) its motivation and differences from other training strategies; (2) a detailed formulation of the two-stage sequential training; (3) the relevant proofs.\linebreak In \cref{sec: ness-bench}, we propose Ness-Bench as a well-defined evaluation protocol: (1) the mathematical definitions of the metrics; (2) the tools required for metric computation. In \cref{sec: comparison Details}, we discuss several remaining details: (1) the richness of action control signals that affects trajectory fidelity; (2) the ablation study of matching objectives; (3) the preservation of distribution along trajectories; (4) the implementation details;  (5) the necessity and effectiveness of the outlier removal demonstrated through experiments; (6) the granularity of streaming output that affects efficiency; (7) the limitations and core code. 
\linebreak In \cref{sec: further exploration-supp}, we conduct an in-depth exploration of our study: (1) the feasibility and effectiveness of the normality application as well as two-stage sequential training demonstrated through experiments; (2) the impact of varying video frame rates on \method dynamics demonstrated through experiments; (3) the proposal of stationary trajectory conditions (STC), an analysis of data trajectory structure from both theoretical and experimental perspectives, and a discussion of future work. 
\vspace{1.0em}

\makeatletter
\patchcmd{\ESO@HookI}
  {\begin{center}\bf\sf{\small \confName}\end{center}}
  {\centering\bf\sf{\small \confName}\par}
  {}{}

\renewcommand{\cvprsect}[1]{%
  \cvprsection[#1]{\texorpdfstring{\hskip -1em.~}{}#1}}
\renewcommand{\cvprsubsect}[1]{%
  \cvprsubsection[#1]{\texorpdfstring{\hskip -1em.~}{}#1}}

\addtocontents{toc}{\protect\setcounter{tocdepth}{2}}
\begingroup
  \hypersetup{linktoc=all,linkcolor=cvprblue!65!black}
  \renewcommand*{\@dotsep}{3}
  \patchcmd{\@dottedtocline}{\hbox{.}}{\hbox{\color{black!35}.}}{}{}
  \tableofcontents
\endgroup
\makeatother

\twocolumn 
\appendix
\section{Foundations of NESS Models}
\label{sec: ness-foundations}
\subsection{Intuition Behind NESS}
Consider a river flowing steadily, observed from a fixed point on the riverbank.
\begin{itemize}
    \item The mean water depth is $2\,\mathrm{m}$ and the mean downstream velocity is $5\,\mathrm{m/s}$, with both remaining constant over time.
    \item Water molecules continuously move downstream through this statistically unchanged state.
\end{itemize}
Local fluctuations, including turbulence, can persist while the statistics remain constant. This illustrates a non-equilibrium steady state (NESS): time-independent statistics together with a persistent probability flow~\citep{Seifert2012StochasticTF}.

\subsection{Formalization of NessFlow}
A \emph{NESS Model} describes dynamics whose probability measure remains invariant while probability mass moves through a nonzero flux. We study one realization of this viewpoint, called \emph{NessFlow}.

\nessflowdef*

Diffusion models typically learn to reverse a time-dependent corruption process. NessFlow models probability transport within an invariant measure.

\subsection{NessFlow Dynamics}
In a Euclidean state space, vector fields are identified with differential one-forms using the Euclidean metric. Under regularity and decay conditions, the Hodge decomposition of a probability flux $\mathbf{J}$ takes the form~\citep{Bhatia2013TheHD}:
\begin{equation}
    \begin{gathered}
        \mathbf{J}=\mathbf{J}_e+\mathbf{J}_c+\mathbf{J}_h,\\
        \mathbf{J}_e=\mathrm{d}\chi=\nabla\chi,\quad \mathbf{J}_c=\delta \omega.
        \label{eq: Hodge decomposition}
    \end{gathered}
\end{equation}
where $\chi$ is a scalar potential, $\omega$ is a two-form, $\mathrm{d}$ is the exterior derivative, and $\delta$ is the Euclidean codifferential. The components $\mathbf{J}_e$, $\mathbf{J}_c$ and $\mathbf{J}_h$ are respectively exact, coexact, and harmonic probability fluxes.  $\mathbf{J}_h$ is harmonic means $\mathrm{d}\mathbf{J}_h=0$ and $\delta\mathbf{J}_h=0$. 

\begin{assumption}[Ambient state space and decay]
\label{ass: foundations-ambient}
Let $\Omega=\mathbb R^\mathrm{D}$, with smooth, square-integrable fluxes and Hodge components. In this class, the space of harmonic one-forms satisfies
\begin{equation}
    \mathcal H^1(\Omega)=\{0\}
    \label{eq: foundations-harmonic-space}
\end{equation}
Consequently,
\begin{equation}
    \mathbf{J}_h=0,\quad \mathbf{J}=\mathbf{J}_e+\mathbf{J}_c.
    \label{eq: foundations-no-harmonic}
\end{equation}
The coexact flux $\mathbf{J}_c$ decays sufficiently rapidly:
\begin{equation}
    \label{eq: coexact flux Jc decays sufficiently rapidly}
    \int_{\Omega}\frac{\|\mathbf{J}_c\|^2}{p}\,\mathrm{d}x<\infty.
\end{equation}
\end{assumption}

\begin{definition}[Underlying stochastic dynamics]
\label{def: foundations-sde}
Let $x_t$ be the particle state, $W_t$ a standard Brownian motion in $\mathbb R^{\mathrm{D}}$, and $T>0$ a constant noise intensity. Consider the It\^o SDE:
\begin{equation}
    \mathrm{d}x_t=b(x_t)\,\mathrm{d}t+\sqrt{2T}\,\mathrm{d}W_t,
    \label{eq: foundations-sde}
\end{equation}
where $b$ is a smooth drift field. 
\end{definition}

\noindent \cref{def: foundations-ness-flow}  already specifies the condition imposed on the dynamical system: a \method $(p, \mathbf{J})$ is a normalized stationary density $p$ together with a nonzero flux $\mathbf{J}$ satisfying
\begin{equation}
    \nabla \cdot \mathbf{J}=0,\qquad \partial_t p+\nabla \cdot \mathbf{J}=0.
    \label{eq: foundation-stationary}
\end{equation}
The SDE in \cref{def: foundations-sde} is required to realize $(p, \mathbf{J})$.
\begin{lemma}[Coexact fluxes are divergence-free]
\label{prop: foundations-coexact}
Let $\omega$ be a smooth two-form, represented by the skew-symmetric matrix $\omega_{ij}=-\omega_{ji}$. With the convention
\begin{equation}
    (\delta \omega)_i=\sum_j\partial_j \omega_{ij},
    \label{eq: foundations-codifferential}
\end{equation}
    every coexact flux $\mathbf{J}_c=\delta \omega$ satisfies
\begin{equation}
\label{eq: coexact-divergence is zero}
    \nabla \cdot \mathbf{J}_c=0.
\end{equation}
\end{lemma}
\begin{proof}
    Applying the codifferential to $\mathbf{J}_c=\delta \omega$ gives
    \begin{equation}
        \delta \mathbf{J}_c=\delta (\delta \omega)=\delta^2\omega=0.
        \label{eq: foudations-codifferential once more}
    \end{equation}
    For a Euclidean one-form $\mathbf{J}$, the codifferential is the negative divergence:
    \begin{equation}
    \label{eq: foundations-codifferential is the negative divergence}
        \delta \mathbf{J}_c=-\sum_i \partial_i(\mathbf{J}_c)_i=-\nabla\cdot \mathbf{J}_c.
    \end{equation}
   Hence $\nabla \cdot \mathbf{J}_c=0$.
   Equivalently, the same conclusion follows directly in coordinates:
\begin{equation}
\begin{aligned}
    \nabla\cdot \mathbf{J}_c&=\sum_{i,j}\partial_i \partial_j \omega_{ij}\\
    &=\frac{1}{2}\sum_{i,j}\partial_i \partial_j (\omega_{ij}+\omega_{ji})\\
    &=0.
\end{aligned}
\end{equation}
\end{proof}

\begin{proposition}[Vanishing exact probability flux]
\label{prop: foundations-exact}
Under \cref{ass: foundations-ambient}, a \method flux satisfies
\begin{equation}
    \mathbf{J}_e=0, \qquad \mathbf{J}=\mathbf{J}_c.
    \label{eq: foundations-flux-coexact}
\end{equation}
\end{proposition}
\begin{proof}
    By the linearity of the divergence,
    \begin{equation}
        \nabla \cdot\mathbf{J}=\nabla \cdot(\mathbf{J}_e+\mathbf{J}_c)=\nabla \cdot \mathbf{J}_e + \nabla \cdot \mathbf{J}_c,
    \end{equation}
    Together with $\nabla \cdot \mathbf{J}=0$ and $\nabla \cdot \mathbf{J}_c=0$ given by \cref{eq: foundations-ness-conditions,eq: coexact-divergence is zero}, this yields $\nabla \cdot \mathbf{J}_e=0$, or equivalently, $\delta\mathbf{J}_e=0$.
    Since $\mathbf{J}_e=\mathrm{d} \chi$ is a one-form,  $\mathrm{d}\mathbf{J}_e=\mathrm{d}^2 \chi=0$. Consequently,
    \begin{equation}
       \mathrm{d}\mathbf{J}_e=0,\quad \delta\mathbf{J}_e=0 \implies \mathbf{J}_e \in \mathcal H^1(\Omega).
    \end{equation}
    By \cref{eq: foundations-harmonic-space,eq: foundations-no-harmonic}, $\mathbf{J}_e=0$ and $\mathbf{J}=\mathbf{J}_c$.
\end{proof}
\begin{lemma}[Fokker--Planck equation]
    \label{lemma: fpe}
    Consider the It\^o SDE
    \begin{equation}
        \mathrm{d}x_t=b(x_t)\,\mathrm{d}t+\sigma\,\mathrm{d}W_t,
    \end{equation}
    where $\sigma$ is a constant diffusion matrix. Its smooth density $p_t$ satisfies~\citep{ma2015complete}
    \begin{equation}
        \partial_t p_t=-\nabla \cdot(bp_t)+\frac12\nabla \cdot (\sigma\sigma^T\nabla p_t).
        \label{eq: fpe}
    \end{equation}
\end{lemma}
\begin{proposition}[Probability flux of the SDE]
\label{prop: sde-flux}
    At density $p$, the standard probability flux of \cref{eq: foundations-sde} is~\citep{Seifert2012StochasticTF}
    \begin{equation}
        \mathbf{J}=bp-T\nabla p.
        \label{eq: sde-flux}
    \end{equation}
\end{proposition}
\begin{proof}
    Substituting $\sigma=\sqrt{2T}\,I$, with $I$ the identity matrix, into \cref{eq: fpe} gives
    \begin{equation}
        \partial_t p_t=-\nabla\cdot (bp_t-T\nabla p_t).
        \label{eq: substitue fpe}
    \end{equation}
    Comparing \cref{eq: substitue fpe} with \cref{eq: foundation-stationary} identifies the flux as
    \begin{equation}
        \mathbf{J}=bp_t-T\nabla p_t.
        \label{eq: sde-flux-t}
    \end{equation}
    At stationarity, $p_t=p$, yielding \cref{eq: sde-flux}.
 \end{proof}
 
 \begin{lemma}[Boltzmann parameterization of a positive density]
\label{lemma: boltzmann}
Let $p$ be a smooth, strictly positive, normalized density. For constants $T>0$ and $\mathcal Z>0$, define
\begin{equation}
    C=-T\log \mathcal Z, \qquad G(x)=-T\log p(x)+C.
    \label{eq: potential}
\end{equation}
Then every density $p$ admits this parameterization:
\begin{equation}
   p(x)=\frac{1}{\mathcal Z} \exp\!\left(-\frac{G(x)}{T} \right),
    \label{eq: Boltzmann parameterization}
\end{equation}
where $Z$ is the normalization constant.
 \end{lemma}
 \begin{proof}
     \cref{eq: potential} gives
     \begin{equation}
          e^{-G(x)/T}=e^{\log p(x)-C/T} =\mathcal Zp(x).
     \end{equation}
     Dividing by $\mathcal Z$ gives \cref{eq: Boltzmann parameterization}. Moreover, integration yields
     \begin{equation}
         \label{eq: Integration}
         \int_{\Omega}e^{-G(x)/T}\,\mathrm{d}x=\mathcal Z\int_{\Omega}p(x)\,\mathrm{d}x=\mathcal Z.
     \end{equation}
     So $Z$ is the corresponding normalization constant.
 \end{proof}
\begin{definition}[Conservative field]
\label{def: conservative}
The potential $G$ defines the conservative field
\begin{equation}
    v_{\mathrm{con}}(x)=-\nabla G(x).
    \label{eq: conservative}
\end{equation}
    
\end{definition}

\noindent Differentiating \cref{eq: Boltzmann parameterization} gives
\begin{equation}
    \nabla p=-\frac{p}{T} \nabla G, \qquad T\nabla p=pv_{\mathrm{con}}.
    \label{eq: differentiating}
\end{equation}
The conservative drift can remain nonzero even when $\mathbf{J}_e=0$: its advective flux is exactly canceled by diffusion,
\begin{equation}
   pv_{\mathrm{con}}-T\nabla p=0.
   \label{eq: cancallation}
\end{equation}

\begin{lemma}[Flux--velocity correspondence]
    \label{lemma: flux-velocity}
    Let  $p_t>0$, and let $\mathbf{J}_t$ be a prescribed probability flux. Defining
    \begin{equation}
        v_t=\frac{\mathbf{J}_t}{p_t}.
        \label{eq: flux-velocity}
    \end{equation}
Under this correspondence, the flux-form and velocity-form continuity equations are equivalent:
    \begin{equation}
        \partial_t p_t+\nabla \cdot \mathbf{J}_t =0\Longleftrightarrow   \partial_t p_t+\nabla \cdot (p_tv_t) =0.
    \end{equation}
\end{lemma}
\begin{proof}
        Multiply \cref{eq: flux-velocity} by $p_t$ and substitute $\mathbf{J}_t=p_tv_t$ into the continuity equation.
\end{proof}
\begin{definition}[Non-conservative field]
    \label{def: nonconservative}
    Applying \cref{eq: flux-velocity} to the parameterized coexact flux defines the corresponding velocity field. This velocity field is necessarily a non-conservative field~\citep{gigli2012second}:
    \begin{equation}
        \label{eq: non-conservative field}
        v_{\mathrm{non}}=\frac{\mathbf{J}_c}{p}.
    \end{equation}
\end{definition}
\begin{proposition}[Conservative--non-conservative drift decomposition]
    \label{prop: decomposition-drift}
    The drift realizing $(p, \mathbf{J})$ decomposes as~\cite{ma2015complete}
    \begin{equation}
        b=v_{\mathrm{con}}+v_{\mathrm{non}}.
        \label{eq: Conservative--non-conservative drift decomposition 1}
    \end{equation}
    Consequently,
    \begin{equation}
        \begin{aligned}
            \mathrm{d}x_t={}&[v_{\mathrm{con}}(x_t)+v_{\mathrm{non}}(x_t)]\,\mathrm{d}t+\sqrt{2T}\,\mathrm{d}W_t.
        \end{aligned}
        \label{eq: de-sde}
    \end{equation}
\end{proposition}
\begin{proof}
    \cref{eq: sde-flux,eq: foundations-flux-coexact} give
    \begin{equation}
        \mathbf{J}_c=bp-T\nabla p.
        \label{eq: coexact flux 1}
    \end{equation}
By \cref{eq: differentiating},
\begin{equation}
        \mathbf{J}_c=bp-pv_{\mathrm{con}}.
        \label{eq: coexact flux 2}
    \end{equation}
Since \cref{eq: non-conservative field} gives $\mathbf{J}_c=pv_{\mathrm{non}}$, it follows that
\begin{equation}
    pv_{\mathrm{non}} = bp-pv_{\mathrm{con}}.
\end{equation}
Division by $p$ gives \cref{eq: Conservative--non-conservative drift decomposition 1}, and \cref{eq: foundations-sde} gives \cref{eq: de-sde}.
\end{proof}

\begin{proposition}[Equivalent ODE]
With the same initial density $p_0$, the deterministic dynamics equivalent to \cref{eq: de-sde} is
\begin{equation}
\label{eq: pf-ode}
\mathrm{d}x_t=v_{\mathrm{non}}(x_t)\mathrm{d}t.
\end{equation}
Here, equivalence refers to both dynamics having the same probability flux $\mathbf{J}$ and preserving the stationary $p_t=p_0$.
\end{proposition}
\begin{proof}
The flux generated by \cref{eq: pf-ode} at density $p$ is
\begin{equation}
\mathbf{J}_{\mathrm{ode}}=pv_{\mathrm{non}}=\mathbf{J}_c=\mathbf{J},
\end{equation}
which is the same as the SDE flux.
By \cref{eq: coexact-divergence is zero},
\begin{equation}
    \label{eq: ode-flux-divergence is zero}
    \nabla \cdot \mathbf{J}_{\mathrm{ode}}=\nabla \cdot \mathbf{J}_c=0.
\end{equation}
By the continuity equation,
\begin{equation}
    \partial_t p=-\nabla\cdot\mathbf J_{\mathrm{ode}}=0.
\end{equation}
Hence, with the initial density $p_0=p$, $p_t=p_0$. 
\end{proof}
This agrees with the probability-flow ODE in \cite{song2021score}.
\begin{proposition}[Invariance under varying $c_{\mathrm{II}}$]
\label{prop: varying conditions}
Fix $c_{\mathrm{I}}$ and initialize dynamics with $p_0=p=p(x\mid c_{\mathrm{I}})$. For a prescribed varying $c_{\mathrm{II}}$, let the conditional velocity $v_{\mathrm{non}}(x, c_{\mathrm{I}},c_{\mathrm{II}}(t))$. Then varying $c_{\mathrm {II}}$ can change the flow while preserving the distribution specified by $c_{\mathrm I}$:
\begin{equation}
    p_t(x)=p_0(x)=p(x\mid c_{\mathrm{I}}).
\end{equation}

\end{proposition}
\begin{proof}
By \cref{eq: foundations-flux-coexact,eq: non-conservative field,eq: Hodge decomposition}, the flux at density $p$ is
\begin{equation}
    \mathbf{J}=\mathbf{J}_c=pv_{\mathrm{non}}(x, c_{\mathrm{I}},c_{\mathrm{II}})=\delta\omega,
\end{equation}
where $\omega=\omega(x, c_{\mathrm{I}},c_{\mathrm{II}}(t))$. 
Since $\delta$ acts only on $x$, 
\begin{equation}
    \partial_t p=-\nabla_x \cdot\mathbf{J}=-\nabla_x\cdot\delta\omega=0.
\end{equation}
Hence, with $p_0=p$,
\begin{equation}
    p_t(x)=p_0(x)=p(x\mid c_{\mathrm{I}}).
\end{equation}
\end{proof}

\section{NessFlow Matching}
\label{sec: nessflow matching}
\begin{table}[t]
\caption{\textbf{Comparison across different generative training dynamics.} $F_{\mathrm{con}}$ and $F_{\mathrm{non}}$ indicate the conservative and non-conservative field components.  $p_{0}=p_{t}$ indicates generation within a stationary distribution. $\mathcal{J}_{\mathrm{non}}$ indicates direct supervision of non-conservative dynamics from temporal increments.}
    \centering
    \renewcommand{\arraystretch}{1}
    \resizebox{\linewidth}{!}{
    \begin{tabular}{lcccc}
    \toprule
    Method&$F_{\mathrm{con}}$& $F_{\mathrm{non}}$& $p_{0}=p_{t}$& $\mathcal{J}_{\mathrm{non}}$\\
    \midrule
    Flow Matching~\citep{lipman2023flow}&\cmark&\xmark&\xmark &\xmark \\
    Flux Matching~\citep{pao2026generative}&\cmark& \cmark&\xmark &\xmark \\
    NessFlow Matching&\cmark& \cmark& \cmark &\cmark \\
    \bottomrule
    \end{tabular}
    }
    \label{tab: comparison with different training method}
\end{table}

Modern machine learning is predominantly data-driven. However, the gap between discrete i.i.d. samples poses an inherent challenge for continuous-dynamics generative modeling. One effective approach is interpolation, especially when models only care about the trajectory endpoints. For example, although data and noise points are discrete, Flow Matching learns continuous velocity via linear interpolation between them. Another approach uses specific architectures and operators to constrain the learned field, especially when field structure matters. For example, Energy-Based Models compute gradients with respect to a scalar to directly generate a gradient field.
\subsection{Asymptotic Matching Criterion}
NessFlow Matching utilizes a different yet predictable route: data scaling.  For video data, higher frame rates enable the model to achieve continuous NessFlow dynamics in the limit. The reason is straightforward: NessFlow models all points along each trajectory within the same stationary distribution; as trajectories connect data points and provide directionality, inherent data transport induces the non-conservative field for model learning. \cref{tab: comparison with different training method} summarizes our differences from Flow Matching and Flux Matching.

We fit a vector field $f_{\theta}: \mathbb{R}^D \to \mathbb{R}^D$ to the target transport $\mathrm{d} x$ ($\Delta x$ as $\Delta t \to 0$, typically provided by a higher frame rate video). 
The overall training dataset consists of videos with constant time $t_{\mathrm{total}}$, thus the amount $M$ of data points for 1-epoch training is $M =\frac{t_{\mathrm{total}}}{\Delta t}$.
We seek to satisfy the following asymptotic matching criterion:
\nessflowmatchingbox{\tag{\ref{eq: nessflow matching}}}

\noindent To satisfy this criterion, we train the non-conservative and conservative branches sequentially using the objectives defined in what follows. We decompose the vector field $f_\theta$:
\begin{equation}
    \label{eq: NessFlow transport}
   f_{\theta}=\psi_{\theta_1} + \phi_{\theta_2}.
\end{equation}
\subsection{Non-conservative Branch Training}
\noindent Since the video data (e.g., two continuous frames) gives the $\Delta
x_{\mathrm non}$ which is only driven by $v_\mathrm{non}$, we set a non-conservative transport
\begin{equation}
    \label{eq: Non-conservative transport}
    \psi_{\theta_1}=\Delta x_{\mathrm non} + \sqrt{2T\Delta t}\epsilon,
\end{equation}
\begin{equation}
    \label{eq: Non-conservative term distribution}
    \epsilon \sim \mathcal{N}(0, I), \psi_{\theta_1} \sim \mathcal{N}(\Delta x_{\mathrm non}, 2T\Delta tI).
\end{equation}

\noindent Then the log-likelihood gradient with respect to $\theta$ is:
\begin{equation}
\label{eq: log-likelihood gradient}
     \nabla_{\theta_1}\ln p(\psi_{\theta_1} \mid \Delta x_{\mathrm non}, T\Delta t)= -\nabla_{\theta_1} \frac{1}{4T\Delta t}\|\psi_{\theta_1} - \Delta x_{\mathrm non}\|^2. 
\end{equation}
\noindent Maximum likelihood estimation (MLE) thus minimizes:
\begin{equation}
\label{eq: training of NessFlow vnon}
\mathcal{J}_{\mathrm{non}}(\theta_1) = \mathbb{E}_{x \sim p_{\mathrm{data}}} \left[\| \psi_{\theta_1}(x, c_{\mathrm{I}}, c_{\mathrm{II}})- \Delta x_{\mathrm non}\|^2 \right].
\end{equation}
\noindent After converging to $\psi_{\hat{\theta}_1}$ , it is worth noting that $\hat{\theta}_1$ is the optimal parameter $\theta_1^*$ of $\psi$ in an unknown temperature $T$.
\subsection{Conservative Branch Training}
\noindent Since $\Delta x_{\mathrm non}=v_\mathrm{non}\Delta t + o(\Delta t)$, with frozen $\hat{\theta}_1$, we have:
\begin{equation}
    \label{eq: lim equation 2}
    \lim_{\Delta t\to 0}\frac{f_{\theta}-\Delta x}{\Delta t}=
    \lim_{\Delta t\to 0}\frac{\phi_{\theta_2}-v_\mathrm{con} \Delta t }{\Delta t},
\end{equation}
\noindent where $\phi_{\theta_2}$ is the conservative transport with sufficient model capacity. 

For asymptotic matching in \cref{eq: nessflow matching}, we demonstrate $\phi_{\theta_2}-v_\mathrm{con} \Delta t$ is $o(\Delta t)$ \textbf{after optimal training}:
\begin{equation}
\label{eq: training of NessFlow vcon}
\begin{aligned}
\mathcal{J}_{\mathrm{con}}(\theta_2) = \mathbb{E}_{x ,\zeta, \tau}\Big[&\| u_{\theta_2}(x+(1-\tau)\zeta,\tau, c_{\mathrm{I}})+\zeta\|^2] ,
\end{aligned}
\end{equation}
where the linear interpolation $x_\tau=x+(1-\tau)\zeta,\tau\sim\mathcal{U}[0,1]$, and $\zeta\sim \mathcal{N}(0, 2T\Delta t I)$. Then $\phi_{\theta _2}$ is defined as
\begin{equation}
    \phi_{\theta_2}(x, c_{\mathrm{I}})\coloneqq\int_0^1u_{\theta_2}(x_\tau,\tau,c_{\mathrm I}) \mathrm d\tau.
    \label{eq: con-flow-transport}
\end{equation}
Although the real dynamical temperature $T$ is unknown, $\psi_{\hat{\theta}_1}$ is an ideal noise generator:
\begin{equation}
    \label{eq: ideal noise generator}
    \psi_{\hat{\theta}_1} -\Delta x_{\mathrm{non}}\sim \mathcal{N}(0, 2T\Delta t I).
\end{equation}
\noindent Let $q_\tau(\cdot\mid c_{\mathrm{I}})$ denote the density along the interpolation:
\begin{equation}
    q_\tau(x_\tau\mid c_{\mathrm{I}})=\mathbb E_\zeta \bigl[p_{\mathrm{data}}\bigl(x_\tau-(1-\tau)\zeta\mid c_{\mathrm I}\bigr)\bigr].
\end{equation}
Minimizing \cref{eq: training of NessFlow vcon} gives the conditional mean, which Tweedie's formula~\citep{efron2011tweedie} expresses as:
\begin{equation}
\begin{aligned}
    u_{\theta_2^*}(x_\tau,\tau, c_{\mathrm I})&=\mathbb E \left[-\zeta \mid x_\tau,\tau,c_{\mathrm I}\right]\\
    &= 2T\Delta t(1-\tau)\nabla_{x_\tau}\ln q_\tau(x_\tau \mid c_{\mathrm I}).
\end{aligned}
\end{equation}
\noindent Taylor expansion and expectation over $\zeta$ give~\citep{alain2014regularized} 

\begin{equation}
    \begin{aligned}
        q_\tau(x_\tau\mid c_{\mathrm I})&=p_{\mathrm{data}}(x\mid c_{\mathrm I})+o(1),\\
        \nabla_{x_\tau}q_\tau(x_\tau\mid c_{\mathrm I})
        &=\nabla_{x}p_{\mathrm{data}}(x\mid c_{\mathrm I})+o(1),\\
        \nabla_{x_\tau}\ln q_\tau(x_\tau\mid c_{\mathrm I})&=\frac{\nabla_{x_\tau} q_\tau(x_\tau\mid c_{\mathrm I})}{q_\tau(x_\tau\mid c_{\mathrm I})}\\
        &=\nabla_{x} \ln p_{\mathrm{data}}(x\mid c_{\mathrm I})+o(1).
    \end{aligned}
\end{equation}
Using $T\nabla_x \ln p_{\mathrm{data}}(x\mid c_{\mathrm I})=-\nabla_x G(x,c_{\mathrm I})$, we obtain
\begin{equation}
\begin{aligned}
    \phi_{\theta_2^*}(x,  c_{\mathrm{I}})&=\int_0^1 2T\Delta t(1-\tau)\nabla_{x_\tau}\ln q_\tau(x_\tau\mid c_{\mathrm I}) \mathrm d \tau \\
    &=\int_0^1 2T\Delta t(1-\tau)\bigl(\nabla_{x} \ln p_{\mathrm{data}}(x\mid c_{\mathrm I})+o(1)\bigr) \mathrm d \tau \\
    &=2T\Delta t\underbrace{\int_0^1(1-\tau)\mathrm d \tau}_{1/2}\nabla_x \ln p_{\mathrm{data}}(x\mid c_{\mathrm I})+o(\Delta t)\\
    &=-\nabla_x G(x,c_{\mathrm I})\Delta t+o(\Delta t).
\end{aligned}
\end{equation}
\subsection{One-step Integration}
\noindent One-step midpoint integration satisfies the asymptotic matching target.
Firstly, the predicted midpoint:
\begin{equation}
    \begin{aligned}
        \widetilde x_{0.5}&=x_0+\frac12u_{\theta_2^*}(x_0,0,c_{\mathrm I})\\
        &=x_0+T\Delta t\nabla_{x_0}\ln q_0(x_0\mid c_{\mathrm I})\\
        &=x+\zeta+\bigl(-\nabla_xG(x, c_{\mathrm I})+o(1)\bigr)\Delta t\\
        &=x+o(1).
    \end{aligned}
\end{equation}
Then the Taylor expansion of the gradient around x gives
\begin{equation}
\begin{aligned}
     \nabla_{\widetilde x_{0.5}}G(\widetilde x_{0.5}, c_{\mathrm I})&=\nabla_xG(x, c_{\mathrm I})+\nabla_x^2G(x, c_{\mathrm I})(\widetilde x_{0.5}-x)\\&+O(\|\widetilde x_{0.5}-x\|^2)\\
     &=\nabla_xG(x, c_{\mathrm I})+o(1).\\
\end{aligned}
\end{equation}
Substituting this expansion into the midpoint update gives
\begin{equation}
    \begin{aligned}
        \phi_{\theta_2^*}^{\mathrm{mid}}(x, c_{\mathrm I})&=u_{\theta_2^*}(\widetilde x_{0.5},0.5,c_{\mathrm I})\\
        &=T\Delta t\nabla_{\widetilde x_{0.5}}\ln q_{0.5}(\widetilde x_{0.5} \mid c_{\mathrm I})\\
        &=\bigl(-\nabla_{\widetilde x_{0.5}}G(\widetilde x_{0.5}, c_{\mathrm I})+o(1)\bigr)\Delta t\\
        &=\bigl(-\nabla_xG(x, c_{\mathrm I})+o(1)\bigr)\Delta t\\
        &=-\nabla_xG(x, c_{\mathrm I})\Delta t+o(\Delta t).
    \end{aligned}
\end{equation}
In conclusion, the efficiency of NessFlow Matching mainly comes from the data-to-data transport distance being smaller than the noise-to-data transport distance. In practice, the classifier-free guidance (CFG)~\citep{ho2022classifier}, action-free guidance  (AFG)~\citep{zhu2026astra}, scaling integration steps, and advanced solvers like UniPC~\citep{zhao2023unipc} might all be beneficial.

\section{Ness-Bench}
\label{sec: ness-bench}
To fairly and robustly evaluate generative world models, we propose the \textbf{Ness-Bench} evaluation protocol. 
To account for diverse model architectures and generative paradigms, we evaluate \textbf{efficiency} from both theoretical and experimental perspectives.
Due to the limited reproducibility of user studies, we tailor a set of 2D and 3D metrics to rigorously assess \textbf{trajectory fidelity}. 
Since generative world modeling is inherently distributional rather than a one-to-one reconstruction task, we measure \textbf{visual and perceptual quality} at the pixel, representation, and model levels. 

\subsection{Efficiency}
\subsubsection{FLOPs: Floating-Point Operations}
This metric measures the theoretical computational cost of generating a pixel frame.
We count matrix multiplications and convolutions in the text encoder, VAE encoder, generator, and VAE decoder, with each multiply-add counted as two FLOPs.
We also include additional computation used by each method, such as depth estimation, geometry processing, and memory retrieval.
The calculation includes all generation steps and guidance passes, as well as computation on conditioning frames and generated frames.
We sum the FLOPs across the test set and divide the total by the number of generated pixel frames retained in the output videos.
We report the result in TFLOPs per pixel frame, where one TFLOPs equals $10^{12}$ floating-point operations.
\subsubsection{GenFPS: Generated Frames per Second}
This experimental metric intuitively measures how many pixel frames could be generated per second on consumer-grade GPUs. We follow four principles:
\begin{itemize}
    \item Adapt all methods to FlashAttention-4~\citep{zadouri2026flashattention}.
    \item Measure only components counted in FLOPs.
    \item Exclude CPU-GPU transfer time.
    \item Measure time continuously if possible.
\end{itemize}
For runtime measurement, each tensor operation intercepted by PyTorch's dispatcher is checked in Python before execution to exclude CPU-GPU transfer time.

\subsection{Trajectory Fidelity}
Let $i=1,..., N$ index the frames used for evaluation, and let $R_{i}, t_{i}$ denote the ground-truth camera rotation and position under the camera-to-world (c2w) convention. $D$ denotes the depth.  
A hat denotes an estimated quantity. 
\subsubsection{ATE: Absolute Trajectory Error}
The ATE metric (lying in $[0, +\infty)$) is defined as
\begin{equation}
    \label{eq: ATE: Position RMSE after Sim(3) alignment of the entire trajectory}
    \mathrm{ATE}=\sqrt{\frac1N\min_{\substack{s>0,\;Q\in SO(3),\;b\in \mathbb R^3}}\sum_{i=1}^{N} \|sQ \hat t_i+b-t_i \|^2}.
\end{equation}
We first use VGGT~\citep{wang2025vggt} to estimate the position $\hat t_i$. We then use Umeyama alignment~\citep{Umeyama1991LeastSquaresEO}, as implemented in evo~\citep{grupp2017evo}:
\begin{equation}
    \label{eq: evo s,q,b}
    (s_\mathrm{evo}, Q_\mathrm{evo}, b_\mathrm{evo}) \in \underset{\substack{s>0,\;Q\in SO(3),\;b\in \mathbb R^3}}{\operatorname{arg\,min}}\sum_{i=1}^{N} \|sQ \hat t_i+b-t_i \|^2.
\end{equation}

\noindent For each video, $s_\mathrm{evo}, Q_\mathrm{evo}, b_\mathrm{evo}$ denote the global scale, rotation, and translation that align the generated trajectory to the ground-truth trajectory, respectively. Then we calculate:
\begin{equation}
    \label{eq: ATE calculation}
    \mathrm{ATE}=\sqrt{\frac1N\sum_{i=1}^{N} \|s_\mathrm{evo}Q_\mathrm{evo} \hat t_i+b_\mathrm{evo}-t_i \|^2}.
\end{equation}

\subsubsection{FDA: Flow Direction Alignment}
Let $\hat{f_{i}}(p)$ denote the optical flow from frame $i$ to frame $i+1$ estimated by RAFT~\citep{teed2020raft}, and let $f_{i}(p)$ denote the expected optical flow obtained by reprojection using ground-truth camera motions and VGGT-estimated depth and intrinsics. 
Reprojection means, for a certain pixel in the current image, calculating the position where that pixel point appears in another image frame. 
Accordingly, the FDA score (lying in $(-1, 1)$) is computed as
\begin{equation}
    \label{eq: FDA definition.}
    \mathrm{FDA} = \operatorname{mean}_{i\text{ valid}} \left[ \operatorname{mean}_{p\text{ valid}} \frac{\hat f_i(p)^\top f_i(p)}{\| \hat f_i(p) \|\, \|f_i(p)\| + \epsilon}\right],
\end{equation}
where $\epsilon=10^{-8}$ is a small constant to avoid division by zero. A valid frame means it can construct the optical flow and have valid pixels. Valid pixels $p$ must have reprojected points inside the image and in front of the camera. 
The depth used for reprojection is aligned as
\begin{equation}
    \label{eq: depth used for reprojection}
    D_{\mathrm{FDA}}=
    \begin{cases}
    s_{\mathrm{evo}}D_{\mathrm{VGGT}},
    & \text{for frame pairs with translation},\\
    1,&\text{for pure rotation}
    .
    \end{cases}
\end{equation}
Valid pixels' flow magnitudes must exceed the threshold:
\begin{equation}
    \label{eq: threshold}
    \| \hat f_i(p) \|\ > 0.1 \text{ and }  \| f_i(p) \|\ > 0.1.
\end{equation}
Each video is averaged only over valid frame pairs and skipped if all are invalid. Pure rotation can still be scored as long as it produces valid optical flow.
\subsubsection{RotErr: Rotation Error}
We first use VGGT~\citep{wang2025vggt} to estimate the rotation $\hat R_i$.  We then use chordal L2 rotation average~\citep{hartley2013rotation}, as implemented in SciPy~\citep{2020SciPy-NMeth}:
\begin{equation}
    Q_{\mathrm{SP}}= \underset{\substack{Q\in SO(3)}}{\operatorname{arg\,min}}\sum_{i=1}^{N} \|R_{i}-Q\hat R_i \|_{F}^2.
\end{equation}
The error (lying in $[0^\circ, 180^\circ]$)  is then computed as
\begin{equation}
    \label{eq: roterr}
    \mathrm{RotErr}=\frac{180}{\pi N}\sum_{i=1}^{N}\arccos\! \left(  \frac{\operatorname{tr}(R_i^\top Q_{\mathrm{SP}}\hat R_i) -1}{2}\right).
\end{equation}

\begin{table*}[t]
\caption{\textbf{Action control signals across methods used in Ness-Bench.} Although modalities can be converted using deterministic algorithms or pretrained models, we report the core model's native requirements for the signals listed in this table.  \xmark: unused; \cmark: used. For WorldPlay and WorldCompass, we evaluate all open-source 5B, 8B, and distilled variants. For PPMem, we evaluate the adaptive and native resolution: (1) resize $480\times 832$ input to  $576\times 998$; (2)pad 13 pixels on the left and right; (3) crop out the borders in the output and resize it to $480\times 832$.}
    \centering
    \setlength{\tabcolsep}{7.1pt}
    \renewcommand{\arraystretch}{1.15}
    \begin{tabular}{lccccccc}
    \toprule
    \multirow{2}{*}[-2pt]{Method} 
     & \multicolumn{7}{c}{Action Control Signals}\\
     \cmidrule(lr){2-8}
    &Initial Frame & Scene Text & Extrinsics & Intrinsics & Depth & Discrete Pose & Motion Text \\
    \midrule
    Astra~\citep{zhu2026astra}          &\cmark&\cmark&\cmark&\xmark&\xmark&\xmark&\xmark\\
    Yume-1.5~\citep{mao2026yume1}          &\cmark& \cmark&\xmark& \xmark&\xmark&\xmark&\cmark\\
    VerseCrafter~\citep{zheng2026versecrafter}          &\cmark& \cmark& \cmark& \cmark&\cmark&\xmark&\xmark\\
    Infinite-World~\citep{wu2026infinite}          &\cmark&\cmark&\xmark&\xmark&\xmark&\cmark& \xmark\\
    WorldPlay~\citep{sun2026worldplay}  &\cmark&\cmark&\cmark&\cmark&\xmark&\cmark&\xmark\\
    WorldCompass~\citep{wang2026worldcompass}          &\cmark& \cmark& \cmark& \cmark& \xmark& \cmark&\xmark\\
    PPMem~\citep{he2026persistent}   &\cmark& \cmark& \cmark& \cmark& \cmark& \xmark&\xmark\\
    \midrule
    \method~(Ours) &\cmark&\cmark&\cmark&\xmark& \xmark&\xmark&\xmark\\
    \bottomrule
    \end{tabular}
    \vspace{-10pt}
    \label{tab:action signal types}
\end{table*}

\subsubsection{TransErr: Translation Error}
The standard TransErr~\citep{he2025cameractrl} aligns generated and ground truth trajectories using their displacements between the first two frames, making it overly sensitive to initial motion. 
Specifically, when both ground truth and generated videos have no displacement between the first two frames, the scaling factor will be computed from an indeterminate form of type $\frac{0}{0}$. We use MegaSaM~\citep{li2025megasam} with UniDepth~\citep{Piccinelli2024UniDepthUM, Piccinelli2025UniDepthV2UM}  to estimate position $\hat t_i$ and rotation $\hat R_i$, then adopt the effective frame displacement median ratio as the scaling factor:
\begin{equation}
    \label{eq: tranerr scale}
    s_{\mathrm{MSM}}=\operatorname{median}_{\substack{1\le i<N\\i\text{ valid}}}\frac{\|t_{i+1}-t_{i} \|}{\|\hat t_{i+1}-\hat t_{i} \|} ,
\end{equation}
where i is valid if 
\begin{equation}
    \label{eq: valid i in transerr}
    \|t_{i+1}-t_{i} \| > 10^{-8} \text{ and } \|\hat t_{i+1}-\hat t_{i} \| > 10^{-8}.
\end{equation}
\noindent If there is no step where both the ground-truth and predicted translations exceed the threshold, the video is skipped. The error (lying in $[0, +\infty)$) is then computed as:
\begin{equation}
    \label{eq: TransErr}
    \mathrm{TransErr}=\sum_{i=1}^{N} \| s_{\mathrm{MSM}}\hat R_1^\top (\hat t_i-\hat t_1)- R_1^\top (t_i-t_1) \|^2.
\end{equation}

\subsection{Visual and Perceptual Quality}

We evaluate at three levels of metrics. For pixel-level metrics, we use Peak Signal-to-Noise Ratio (PSNR) and Structural Similarity Index Measure (SSIM)~\citep{Wang2004ImageQA} to assess video fidelity. For representation-level metrics, we use Learned Perceptual Image Patch Similarity (LPIPS)~\citep{Zhang2018TheUE} and Clean Fr\'{e}chet Inception Distance (Clean-FID)~\citep{heusel2017gans,parmar2022aliased} to assess perceptual and distributional similarity. 
These metrics are computed using IQA-PyTorch~\citep{pyiqa} with AlexNet~\cite{krizhevsky2012imagenet} and Inception-v3~\cite{Szegedy2016RethinkingTI}. 
PSNR, SSIM, and LPIPS are averaged over all generated frames of the retained videos with equal weight per frame, whereas Clean-FID pools the generated-frame features from all videos into a set and is computed only once across the entire evaluation set.
For model-level metrics, we use VBench~\citep{huang2024vbench} to assess the Subject Consistency (SC), Background Consistency (BC), Motion Smoothness (MS), Aesthetic Quality (AQ), and Imaging Quality (IQ). All nine metrics above exclude the conditioning initial frame and evaluate only the generated frames.
\vspace{-5pt}
\paragraph{Outlier Removal.} For each metric except Clean-FID, TFLOPs, and GenFPS, we generate one video per ground truth across the test set and discard the single highest- and lowest-scoring videos before computing the final average. 


\section{Further Discussion}   
\label{sec: comparison Details}
\subsection{Action Control Signals}
The action modality is another element in trajectory fidelity. This point has been less considered in the comparison of fairness in previous works, or adding new modalities itself is the content of the contribution. Intuitively, as we discussed in \cref{sec: related work}, the richness of the action modality should be positively correlated with the control accuracy of camera poses. However, as shown in \cref{tab:action signal types}, SOTA baselines generally adopt different native signal inputs, and rashly modifying them would only render them completely unusable. Therefore, what we can do is use the complete modalities of each respective method and restrict our modality input. Apart from the necessary initial frame and scene text, we only use camera extrinsics. Through this setting, at least in our evaluation set and in the perspective of action control signals, we neither overestimate our own method nor underestimate the baselines.

\begin{table*}[t]
\caption{\textbf{Matching Objective Ablation.} To further validate the effectiveness of NessFlow Matching, we use the same backbone as in \cref{tab: results_efficiency_fidelity} and replace the training objective. All variants are trained for 50K steps. We use VBench~\citep{huang2024vbench} to compute Subject Consistency (SC), Background Consistency (BC), Motion Smoothness (MS), Aesthetic Quality (AQ), and Imaging Quality (IQ). Better results within each group are in \textbf{bold}. We observe: (1) In NessFlow, using NessFlow Matching outperforms standard flow matching and trivial direct residual matching overall. (2) For Clean-FID (C-FID), which evaluates the distribution gap between generated frames and ground truth frames, $\psi$ and $\phi$ all achieve significant improvements. These further demonstrate the effectiveness of our method.}
    \centering
    \setlength{\tabcolsep}{8pt}
    \renewcommand{\arraystretch}{1.15}
    \begin{tabular}{ccccccllll}
    \toprule
    Method &RotErr $\downarrow$ &TransErr $\downarrow$ &LPIPS$\downarrow$ & C-FID$\downarrow$ &SC$\uparrow$ &BC$\uparrow$ & MS$\uparrow$&AQ$\uparrow$ &IQ$\uparrow$\\
    \midrule
    Flow Matching $\psi$ &4.530&12.305&0.712& 182.097&0.713& 0.811& 0.976& 0.340&\textbf{0.505}\\
    \method $\psi$~(Ours) &\textbf{1.661}&\textbf{2.858}&\textbf{0.530}&   \textbf{94.247}& \textbf{0.875}& \textbf{0.886}& \textbf{0.986}& \textbf{0.468}&0.478\\
    \midrule
    Direct Matching $\phi$ &\textbf{0.429}&0.296&0.364& 61.789&0.912& 0.905& \textbf{0.989}& 0.517&0.593\\
    \method $\phi$~(Ours) &0.438&\textbf{0.144}&\textbf{0.304}&  \textbf{32.917}& \textbf{0.933}& \textbf{0.920}& \textbf{0.989}& \textbf{0.540}&\textbf{0.696}\\
    \bottomrule
    \end{tabular}
    \label{tab: comparison with different training stage-supp}
\end{table*}
\begin{figure*}
    \centering
    \includegraphics[width=\linewidth]{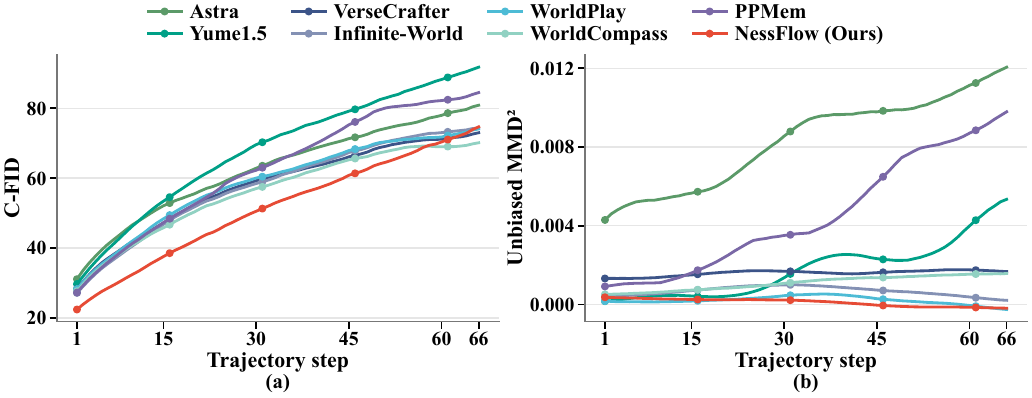}
    \caption{\textbf{Distribution preservation along trajectories.} We evaluate \textbf{(a)} Clean-FID (C-FID) and \textbf{(b)} Unbiased $\mathrm{MMD}^2$ between generated and ground-truth frames using a 15-frame sliding window (1,500 frames per window across 100 videos). While C-FID rises across all methods, NessFlow achieves the lowest C-FID over nearly the entire trajectory, converging only near the final windows with compute-heavy baselines (WorldCompass and VerseCrafter, requiring $100\times$--$230\times$ more FLOPs). Meanwhile, \method maintains near-zero Unbiased $\mathrm{MMD}^2$ throughout the trajectory, confirming stable macroscopic distribution preservation without severe drift.}
    \label{fig:distribution_preservation}
\end{figure*}
\subsection{Matching Objective Ablation}
As shown in \cref{tab: comparison with different training stage-supp}, for further validation of NessFlow Matching, we use the same backbone as in \cref{tab: results_efficiency_fidelity} and replace the training objective. Specifically, for $\psi$, besides our one-step transport, an alternative is standard flow matching, which constructs a linear interpolation ($x\sim p_{\mathrm{data}}, \tau\sim\mathcal{U}[0,1]$) between two consecutive latents and trains the model to predict the velocity at the corresponding position:
\begin{equation}
    \mathcal{J}_{\mathrm{FM}}(\theta_1)=\mathbb{E}_{x,\tau}\left[ \|\psi_{\theta_1}(x+\tau\Delta x_{\mathrm{non}},\tau,c_{\mathrm{I}},c_{\mathrm{II}})-\Delta x_{\mathrm{non}} \|^2\right].
\end{equation}
For $\phi$, besides our conservative field learning, a trivial alternative is to directly predict the target with frozen $\hat{\theta}_1$:
\begin{equation}
\mathcal{J}_{\mathrm{Direct}}(\theta_2)=\mathbb{E}_{x}\left[ \|\phi_{\theta_2}(x+\psi_{\hat{\theta}_1}) + \psi_{\hat{\theta}_1}(x,c_{\mathrm{I}},c_{\mathrm{II}})-\Delta x_{\mathrm{non}} \|^2\right].
\end{equation}
The results show that (1) in NessFlow, using NessFlow Matching outperforms standard flow matching and trivial direct residual matching overall. (2) For C-FID, which evaluates the distribution gap between generated frames and ground truth frames, $\psi$ and $\phi$ both achieve significant improvements. From the perspective of the number of function evaluations (NFEs) during inference, we can also observe the efficiency of \method Matching: flow matching typically requires $>10$ NFEs; 50 is a common value among the baselines shown in \cref{tab: results_efficiency_fidelity}. In $\psi$, we use 10 NFEs for flow matching, yet it underperforms \method Matching with 1 NFE. In $\phi$, one-step midpoint integration needs 2 NFEs, introducing a minor overhead while significantly outperforming direct matching with 1 NFE. These observations further demonstrate that our method effectively improves efficiency, visual quality, and distribution stationarity.
\clearpage
\subsection{Distribution Preservation along Trajectories}
\label{sec: distribution preservation along trajectories}
Conceptually, \method maintains the stationarity of the entire marginal distribution $p_{\mathrm{data}}$. More specifically, each frame $x$ is a particle from the entire marginal distribution $p_{\mathrm{data}}$, which can be written as $x\sim p_{\mathrm{data}}$. As shown in \cref{tab: Quantitative comparison of visual and perceptual quality across different methods on Sekai and SpatialVID,tab: Quantitative comparison of visual and perceptual quality across different methods on Sekai and SpatialVID-raw}, the best C-FID scores as well as the ground-truth-related metrics in the tables demonstrate the superior distribution preservation of \method. Furthermore, \cref{fig: teaser} shows that \method exhibits superior robustness across transports of varying difficulty inside $p_{\mathrm{data}}$. 

Notably, the distributions $p_i$ formed by the particles at the $i$-th position on the trajectories (or the rollouts for the autoregressive methods) are all subdistributions of the marginal distribution $p_{\mathrm{data}}$. Here, we further conduct experiments to illustrate the distribution preservation along the trajectories. As shown in \cref{fig:distribution_preservation}, we evaluate \textbf{(a)} C-FID and \textbf{(b)} Unbiased $\mathrm{MMD}^2$ between generated and ground-truth frames using a 15-frame sliding window (1,500 frames per window across 100 videos). We provide the details of Unbiased $\mathrm{MMD}^2$ computation as follows:
\begin{itemize}
\item We sample one frame $I_i$ from each of the 100 ground-truth trajectories and flatten its normalized RGB values as $u_i=\operatorname{vec}(I_i/127.5-1)$. The squared bandwidth is the median of the 4950 pairwise squared Euclidean distances:
\begin{equation}
    \sigma^2=\underset{1\leq i<j\leq100}{\operatorname{median}}\|u_i-u_j\|_2^2.
\end{equation}
\item With $\sigma=766.1$, the Gaussian kernel is
\begin{equation}
    k(a,b)=\exp\!\left(-\frac{\|a-b\|_2^2}{2\sigma^2} \right).
\end{equation}
\item For each 15-frame window $[t,t+14]$, $t=1,\ldots,66$, we compute the Unbiased $\mathrm{MMD}^2$ as
\begin{equation}
    \begin{aligned}
    \widehat{\mathrm{MMD}^2}(t)
    &=\frac{1}{|\mathcal P_t|}\sum_{(i,j)\in\mathcal P_t}
      \Bigl[k(x_i,x_j)+k(y_i,y_j)\\
    &\qquad{}-k(x_i,y_j)-k(y_i,x_j)\Bigr],
\end{aligned}
\end{equation}
where $x_i$ and $y_i$ denote the normalized pixel vectors of corresponding generated and ground-truth frames, and $\mathcal P_t$ is the set of all cross-video pairs $(i,j)$ within the window.
\end{itemize}

While C-FID rises across all methods, NessFlow achieves the lowest C-FID over nearly the entire trajectory, converging only near the final windows with compute-heavy baselines (WorldCompass and VerseCrafter, requiring $100\times$--$230\times$ more FLOPs). Meanwhile, \method maintains near-zero Unbiased $\mathrm{MMD}^2$ throughout the trajectory, confirming stable macroscopic distribution preservation without severe drift.
See \cref{sec:traj_non_con_dist} for further exploration of future improvement through data scaling.
\begin{figure}
    \centering
    \includegraphics[width=1\linewidth]{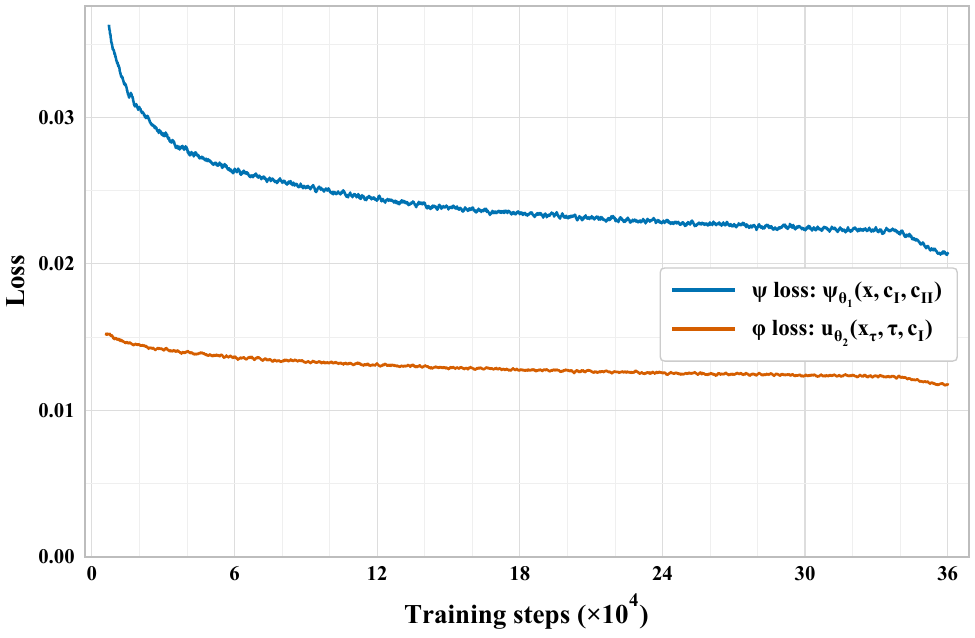}
    \vspace{-15pt}
    \caption{\textbf{Sequential training losses.} (1K-step mean, top 2\% omitted) Overall, training remains stable, with fast cosine annealing in late training (final 25K steps) effectively lowering the loss. }
    \label{fig:training losses.}
    \vspace{-10pt}
\end{figure}
\subsection{Implementation Details}
As shown in \cref{tab: comparison with different training stage-supp}, we adopt different trainable parameter strategies for the models in the two stages. Due to the differences between \method and diffusion models, utilizing the pre-trained weights presents challenges. To maximize utilization, we freeze the cross-attention, the text encoder, and the backbone FFN, while making the self-attention fully trainable. We consider that the first-stage $\psi$ differs more from diffusion than the second-stage $\phi$; therefore, in addition to removing the time-input MLP network, we incorporate LoRA fine-tuning. To make the model's initial output as close as possible to that of the base model, we set the FFN residual gates ($g_{\mathrm{ffn}}$, as shown in \cref{eq: gated ffn}) and LoRA output matrix to zero. The sequential training losses with a global batch size of 32 are shown in \cref{fig:training losses.}.
\vspace{-13pt}
\paragraph{Implementation Remarks:}\begin{itemize}
    \item \emph{Shifted logit-normal time training.} We adopt a shifted logit-normal time sampling ($\sigma=1$, $\mu=0$, $\text{shift}=2$) during training. Its strictly positive support on $(0,1)$ preserves the same pointwise MSE minimizer for $u_{\theta_2}^*$ as uniform sampling $\mathcal{U}[0,1]$, while allocating finite network capacity more effectively to intermediate noise levels. This is also a standard trick in flow-matching models.
    \item \emph{Mild damping.} In practice, because $\psi$-residuals at finite $\Delta t$ exhibit heavy tails (\cref{fig:normality of residuals-supp}), the learned conservative force is slightly aggressive. Empirically, inference from the endpoint time $s=1$ achieves strong performance (e.g., TransErr $0.12$, PSNR $17.35$, Clean-FID $34.59$, down from $63.36$ w/o $\phi$). Starting at $s=0.9$ acts as mild damping. Some modern solvers (e.g., UniPC~\cite{zhao2023unipc} in Wan2.1) also do not start from the exact endpoint.
    \item \emph{Without CFG.} Many previous works use classifier-free guidance (CFG)~\citep{ho2022classifier} and tune its strength to gain improvement. Preliminary experiments show that CFG is also effective for our method, but we do not introduce this trick for now to improve the generality of the comparison.
\end{itemize}
\clearpage
\begin{table*}[t]
\caption{\textbf{Details of trainable parameters.} The hidden dimension of Gated FFN is 1536 in $\psi$ and 3072 in $\phi$. We use a standard LoRA configuration (rank=8 and alpha=16) in the $\psi$ FFN. In $\psi$, we remove the Time MLP and leave the time embeddings trainable.  Additionally, in both $\psi$ and $\phi$ initialization, we use Kaiming uniform initialization for the Gated FFN projections and LoRA input matrix, and set the FFN residual gates ($g_{\mathrm{ffn}}$, as shown in \cref{eq: gated ffn}) and LoRA output matrix to zero.}
    \centering
    \setlength{\tabcolsep}{10.3pt}
    \renewcommand{\arraystretch}{1.15}
    
    \begin{tabular}{cccccccc}
    \toprule
    Module &Self-Attn &Gated FFN &Cross-Attn&FFN& Time MLP &Time Embs. &Text Encoder\\
    \midrule
    $\psi$ &Trainable &Trainable &Frozen&LoRA&Removed &Trainable  &Frozen\\
    $\phi$ &Trainable &Trainable &Frozen&Frozen& Trainable &Trainable  &Frozen\\
    \bottomrule
    \end{tabular}
    \label{tab: comparison with different training stage-supp}
    \vspace{-5pt}
\end{table*}

\begin{table*}[t]
\caption{\textbf{Quantitative comparison of efficiency and trajectory fidelity across different methods without outlier removal.} All methods generate videos at a resolution of 480$\times$832. GenFPS measures the experimentally generated frames per second on a single RTX 5090 with FlashAttention-4~\citep{zadouri2026flashattention}. TFLOPS measures the theoretical computational cost to generate a frame. GT Recon represents the ground-truth reconstruction using VAE from Wan2.1-T2V-1.3B~\citep{wan2.1}. Best results are shown in \textbf{bold}, and second-best results are \underline{underlined}.}
    \centering
    \setlength{\tabcolsep}{13.8pt}
    \renewcommand{\arraystretch}{1.15}
    \begin{tabular}{lcccccc}
    \toprule
    Method & TFLOPs $\downarrow$ & GenFPS $\uparrow$ & FDA $\uparrow$ & ATE $\downarrow$ & RotErr $\downarrow$ & TransErr $\downarrow$ \\
    \midrule
     GT Recon &5.5&9.034& 0.883& 0.011&0.558& 0.173\\
     \midrule
    Astra~\citep{zhu2026astra}          & 292.3&0.438& 0.387&\underline{0.041}& 2.582&7.547 \\
    Yume1.5~\citep{mao2026yume1}          & 18.7& 3.440& 0.536& 0.047& 4.444& 0.994\\
    VerseCrafter~\citep{zheng2026versecrafter}          &2746.9&0.063 & 0.695& 0.043 &0.959&0.485\\
    Infinite-World~\citep{wu2026infinite}          & 453.8& 0.335& 0.494& 0.056& 2.541&4.920 \\
    WorldPlay-5B-D~\citep{sun2026worldplay}& \underline{18.6}& \underline{5.316}& 0.511& 0.070& 2.130& 1.268\\
 WorldPlay-8B-D~\citep{sun2026worldplay}& 106.1& 1.283& 0.347&  0.054& 2.173&0.915\\
 WorldPlay-8B~\citep{sun2026worldplay}& 1463.7& 0.106& 0.365& 0.060& 2.596&4.221\\
    WorldCompass~\citep{wang2026worldcompass}          & 1189.1& 0.130& 0.322& 0.070& 1.931& 1.161\\
    PPMem~\citep{he2026persistent}   & 777.4& 0.196& 0.696& 0.050& 0.653& \underline{0.449}\\
    PPMem~\textsuperscript{*}~\citep{he2026persistent}   & 1330.6& 0.124& \underline{0.734}& 0.049& \textbf{0.359}& 1.015\\
    \midrule
 \method~(Ours)&\textbf{11.9}& \textbf{7.097}& \textbf{0.839}&\textbf{0.024} &\underline{0.598} &\textbf{0.154}\\
 \bottomrule
    \end{tabular}
    \vspace{-5pt}
    \label{tab: results_efficiency_fidelity-raw-supp}
\end{table*}

\begin{table*}[b]
\caption{\textbf{Quantitative comparison of visual and perceptual quality across different methods without outlier removal.} PSNR, SSIM, LPIPS and C-FID, require ground-truth videos. In contrast, the model-level metrics SC, BC, MS, AQ, and IQ, computed using VBench~\citep{huang2024vbench}, do not require ground-truth videos. All methods generate videos at a resolution of 480$\times$832. Best results are shown in \textbf{bold}, and second-best results are \underline{underlined}. GT Recon represents the ground-truth reconstruction using VAE from Wan2.1-T2V-1.3B~\citep{wan2.1}. Constrained by the latent-space compression base model, even the metrics directly from ground-truth reconstruction fail to achieve the highest score on any VBench metric; \emph{therefore, not achieving the highest scores on VBench metrics should not be regarded as a limitation.}}
     \label{tab: Quantitative comparison of visual and perceptual quality across different methods on Sekai and SpatialVID-raw}
    \centering
    \setlength{\tabcolsep}{8.6pt} 
    \renewcommand{\arraystretch}{1.15}
    \begin{NiceTabular}{lcccc|ccccc}
    \toprule
    Method &PSNR$\uparrow$ 
 &SSIM$\uparrow$ 
 &LPIPS$\downarrow$ 
&C-FID$\downarrow$& SC$\uparrow$& BC$\uparrow$& MS$\uparrow$& AQ$\uparrow$& IQ$\uparrow$\\
    \midrule
    GT Recon     &31.042
 &0.915 
 &0.034 
&1.111 & 0.945 & 0.928 & 0.988& 0.554& 0.700\\
\midrule
    Astra~\citep{zhu2026astra}           &14.006
 &0.414 
 &0.487 
&36.411 &0.939&0.911&0.986&0.536&0.674\\

    Yume1.5~\citep{mao2026yume1}           &13.751
 &0.416 
 &0.502 
&41.518 &0.908 & 0.903&0.982 & 0.521&0.684 \\
    VerseCrafter~\citep{zheng2026versecrafter}           &15.055
 &0.449 
 &\underline{0.385}&33.845& 0.952& 0.927& 0.990& 0.554& \underline{0.714}\\
    Infinite-World~\citep{wu2026infinite}           &14.470
 &0.420
 &0.433 
&34.639 &0.953& 0.923&0.990& 0.549&\underline{0.714} \\
    WorldPlay-5B-D~\citep{sun2026worldplay}&14.017
 &0.399
 &0.464 
&37.989 &0.939 & 0.912&0.976 &0.541 & \textbf{0.719}\\
 WorldPlay-8B-D~\citep{sun2026worldplay}& 15.150& 0.451& 0.412& 37.486& \textbf{0.976}& \textbf{0.952}& \textbf{0.994}& \textbf{0.571}&0.699\\
 WorldPlay-8B~\citep{sun2026worldplay}&14.789 & 0.446& 0.445& 34.531&  0.949& \underline{0.932}& \underline{0.991}&0.560 &0.684\\
    WorldCompass~\citep{wang2026worldcompass}           &14.404
 &0.420
 &0.439 
&\underline{33.045}& \underline{0.959}& 0.930& 0.989& \underline{0.567}& \textbf{0.719}\\
    PPMem~\citep{he2026persistent}    &15.270
 &0.461
 &0.413 
&36.954 & 0.937& 0.917& 0.985& 0.519& 0.648\\
    PPMem~\textsuperscript{*}~\citep{he2026persistent}    &\underline{15.624}
 &\underline{0.470}
 &0.396 
& 35.934 & 0.950& 0.921& 0.987& 0.527& 0.666\\
    \midrule
 \method~(Ours)& \textbf{17.586} &\textbf{0.526}&\textbf{0.322}&\textbf{31.174}& 0.934&0.921&0.986&0.541&0.692\\
 \bottomrule
    \end{NiceTabular}
    \vspace{-15pt}
\end{table*}
\clearpage

\begin{table}[t]
\caption{\textbf{Outlier Removal.} MOD and AOD denote the maximum and average outlier dominance. MVS and AVS denote the maximum and average variance shrinkage. Except for Clean-FID, TFLOPs, and GenFPS, we first compute each metric OD from all samples before outlier removal and VS after outlier removal; we then take the maximum and average across metrics. Our handling effectively alleviates the overwhelming of the overall signal by some extreme samples. All values are shown in percentage ($\%$).}
     \label{tab: outlier-stratedy-supp}
    \centering
    \setlength{\tabcolsep}{6.5pt} 
    \renewcommand{\arraystretch}{1.15}
    \begin{NiceTabular}{lcc|cc}
    \toprule
    Method &MOD &AOD&MVS&AVS\\
    \midrule
    GT Recon &52.9 & 7.9& 97.6&27.7\\
\midrule
    Astra~\citep{zhu2026astra}           &80.5&8.9&99.4&21.4\\
    Yume1.5~\citep{mao2026yume1}       &47.7&6.4&89.1& 19.5\\
    VerseCrafter~\citep{zheng2026versecrafter}   &12.5&3.5&32.8&14.6\\
    Infinite-World~\citep{wu2026infinite}      &61.0&7.6&81.7&22.0 \\
    WorldPlay-5B-D~\citep{sun2026worldplay}&55.0&7.5&96.9&23.0\\
 WorldPlay-8B-D~\citep{sun2026worldplay}&16.4&3.7 &48.5 &19.4\\
 WorldPlay-8B~\citep{sun2026worldplay}&51.9&6.5&89.8&20.1\\
    WorldCompass~\citep{wang2026worldcompass}   &18.1&4.2&64.1&22.1\\
    PPMem~\citep{he2026persistent}   &43.2&5.6&98.6&17.6\\
    PPMem~\textsuperscript{*}~\citep{he2026persistent} &54.9&6.9&95.4&24.4\\
    \midrule
 \method~(Ours)&42.8&7.1&77.7&26.4\\
 \bottomrule
    \end{NiceTabular}
     \vspace{-10pt}
\end{table}
\subsection{Outlier Removal}
In Ness-Bench, we perform outlier removal for each metric except Clean-FID, TFLOPs, and GenFPS: generate one video per ground truth and discard the single highest- and lowest-scoring videos before computing the final average. 

The strategy is mainly designed for two reasons: (1) the extremely expensive computational consumption of the previous state-of-the-art baselines. RTX 5090 GPU is already a top-tier consumer-grade GPU. However, measured on a single RTX 5090 GPU, excluding CPU-GPU transfer time, one run of generating 100 videos requires more than 5.5 days, whereas in practice, because many methods have very high peak VRAM, even the RTX 5090 GPU with as much as 32GB cannot simultaneously load all the weights it requires and must perform CPU-GPU transfer, making the actual cost more than 14 GPU-days. (2) Signal overwhelming. In fact, within the same metric, each video sample is one i.i.d. evaluation; therefore, outlier dominance (OD) and variance shrinkage (VS) can first be computed (in percentage) at the sample level within each metric. Unlike synthetic visuals, the ground truth of real interactive scenes is, in the first place, only video, and labels rely on model-based annotations provided by the dataset authors, which also introduces greater volatility. As shown in \cref{tab: outlier-stratedy-supp}, we find that some extreme values in the evaluation have excessively high signal strength (in terms of the absolute value of their metric), severely overwhelming the remaining samples; meanwhile, outlier removal can effectively reduce the variance. Besides these observations, as shown in \cref{tab: results_efficiency_fidelity-raw-supp,tab: Quantitative comparison of visual and perceptual quality across different methods on Sekai and SpatialVID-raw}, we also provide the raw data comparison for reference. In fact, in terms of rankings, we achieve even better performance than in the main text; therefore, outlier removal neither underestimates the SOTA baselines nor overestimates our method. Essentially, we do this for a more robust comparison.

\begin{table}[t]
\caption{\textbf{Fine-grained Streaming Output.} Lat. Unit and Pix. Unit denote the minimum granularity of each method in the latent space and pixel space during streaming output, respectively. }
     \label{tab: fine-grained streaming output-supp}
    \centering
    \setlength{\tabcolsep}{4.4pt} 
    \renewcommand{\arraystretch}{1.15}
    \begin{NiceTabular}{lccc}
    \toprule
    Method &Streaming&Lat. Unit&Pix. Unit\\
    \midrule
    GT Recon  &\cmark &1&4\\
\midrule
    Astra~\citep{zhu2026astra}          &\cmark &8&32\\
    Yume1.5~\citep{mao2026yume1}       &\cmark &8&29\\
    VerseCrafter~\citep{zheng2026versecrafter}  &\xmark &-&-\\
    Infinite-World~\citep{wu2026infinite}     &\cmark &20&80 \\
 WorldPlay~\citep{sun2026worldplay}&\cmark &4&12/16\\
    WorldCompass~\citep{wang2026worldcompass} &\cmark &4&12/16\\
    PPMem~\citep{he2026persistent}  &\cmark &24&24\\
    \midrule
 \method~(Ours)&\cmark &1&4\\
 \bottomrule
    \end{NiceTabular}
     \vspace{-10pt}
\end{table}
\subsection{Fine-grained Streaming Output}
Streaming output is another element of efficiency. From the user's perspective, if three models $a$, $b$ and $c$ have the same overall efficiency and quality, where $a$ must generate the entire video at once, $b$ generates every 32 frames, and $c$ allows generation every 4 frames, the evaluation of models should be $c>b>a$. This is because model $c$ not only provides fine-grained control, but also avoids wasteful generation. As shown in \cref{tab: fine-grained streaming output-supp}, we summarize the minimum granularity of each method in the latent space and pixel space during streaming output. Previous baselines typically operate at the chunk level, where multiple latent frames within each chunk are jointly generated, consistently across both training and inference:(1) As shown in \cref{fig: teaser}, when we only require generating one frame, the impact of streaming output granularity is relatively large. We measure the $8\times$ RTX 5090 GPUs parallel time, excluding the redundant VAE decoding time for non-first latents. Our method achieves a significant speedup. (2) As shown in \cref{tab: results_efficiency_fidelity}, due to the large total number of frames, the impact is relatively small. Generation proceeds as follows: Yume1.5, Infinite-World, WorldPlay, and WorldCompass all first generate complete chunks and then retain the first 96 frames. Among them, the algorithms of WorldPlay and WorldCompass determine that the first chunk adds only 12-pixel frames. Astra and PPMem divide evenly. Our method consistently achieves optimal efficiency. In general, we validate the state-of-the-art efficiency of our method from multiple perspectives.
\clearpage

\begin{figure}
    \centering
    \includegraphics[width=\linewidth]{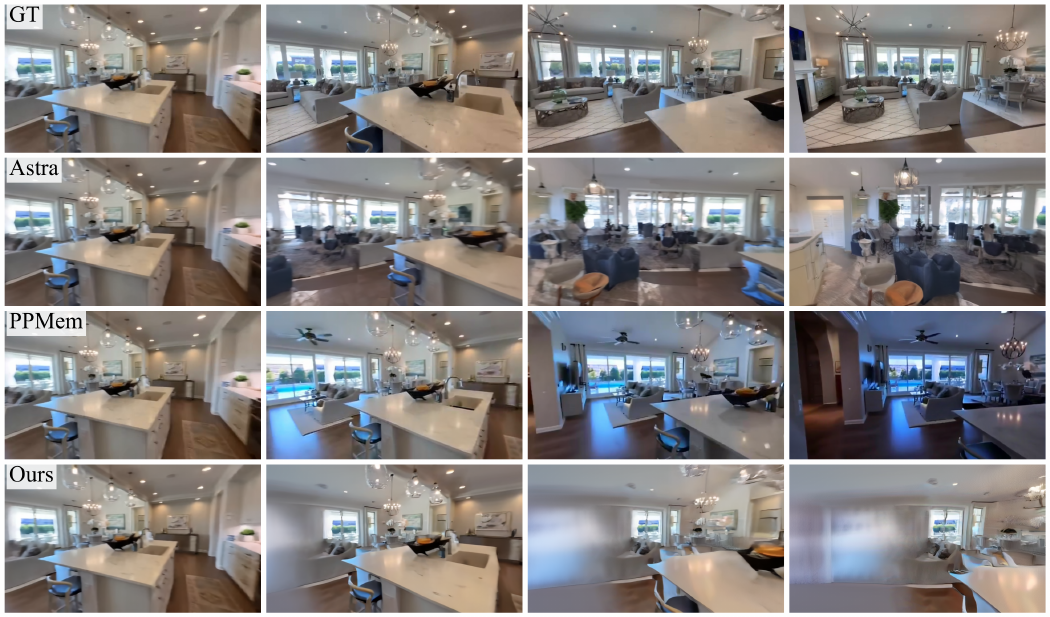}
    \caption{\textbf{Failure case discussion.} Our method maintains good trajectory fidelity and avoids sudden hallucinations (e.g., sudden darkening or object replacement), while synthesizing unseen objects in non-co-visible regions remains a challenging task.}
    \label{fig:failure_case-supp}
\end{figure}
\subsection{Limitation}
While our method achieves high fidelity in co-visible regions, synthesizing unseen objects in non-co-visible regions remains a challenging task. 
As shown in \cref{fig:failure_case-supp}, we discuss the failure case: our method maintains good trajectory fidelity and avoids sudden hallucinations, such as sudden darkening of the scene or replacement of scene objects, but it exhibits blurriness in edge prediction.
This is also understandable from dynamics: it leverages the smaller transport distance within the data manifold and is therefore also sensitive to it. For visual prediction from scratch, local curvature and transport distance (e.g., the curve tail in \cref{fig: teaser}) are relatively larger, which can pose challenges.
On the one hand, NessFlow Matching provides an approach to alleviate this limitation through brute-force data scaling, i.e., increasing the frame rate. 
On the other hand, how to resolve it from a mechanistic perspective is a direction for future work.

\subsection{Core Code}
\begingroup
\renewcommand{\thefootnote}{\fnsymbol{footnote}}
\noindent\mbox{We present our core code as follows:\textsuperscript{*}}\par
\AddToShipoutPicture*{%
  \AtTextLowerLeft{\put(0,-12){%
    \makebox[\textwidth][l]{\normalfont\footnotesize\color{black}%
      \textsuperscript{*}\,The code, checkpoints, and logs will be made publicly available upon publication.}}}}
\begingroup
\tcbset{nesspanel/.style={
  width=\linewidth, colback=black!1, colframe=black!32,
  colbacktitle=cvprblue!8, coltitle=black, fonttitle=\small\bfseries,
  boxrule=.45pt, titlerule=.35pt, arc=1mm, boxsep=0pt,
  left=6pt, right=6pt, top=5pt, bottom=5pt,
  toptitle=3.5pt, bottomtitle=3.5pt, before skip=0pt, after skip=0pt,
  fontupper=\small}}
\def\nessleading{10.8pt}
\lstset{language=Python, basicstyle=\normalfont\fontfamily{cmtt}\fontsize{9}{\nessleading}\selectfont,
  keywordstyle=\color{cvprblue!65!black}, identifierstyle=\color{black},
  columns=fullflexible, keepspaces=true, showstringspaces=false,
  literate={_}{{\char95}}1 {-}{{\char45}}1 {*}{{\char42}}1,
  numbers=none, frame=none, breaklines=false, xleftmargin=0pt,
  aboveskip=0pt, belowskip=0pt}
\newcommand{\nessstage}[1]{\textcolor{cvprblue!65!black}{#1}\enspace}

\vspace{4pt plus 1fill}
\begin{tcolorbox}[nesspanel,title={\nessstage{01}Non-conservative transport\hfill$\psi$}]
The first latent \texttt{ref} stays fixed. For each pair of consecutive latents (\texttt{state}, \texttt{target}), \texttt{cond} supplies the action, its modality label, and the scene text.\par\smallskip
\begin{lstlisting}
import torch
from torch.nn.functional import mse_loss

def propose(psi, ref, state, cond):
    dx = psi.direct_velocity(ref, state, *cond)
    return state.float() + dx

def psi_loss(psi, ref, state, target, cond):
    pred = propose(psi, ref, state, cond)
    return mse_loss(pred, target.float())
\end{lstlisting}
\end{tcolorbox}

\newpage
\def\nessleading{11.2pt}
\begin{tcolorbox}[nesspanel,title={\nessstage{02}NessFlow Matching\hfill$s=1-\tau$}]
Freeze $\psi$. Its residual $r=\hat y-y$ measures the error between the proposal $\hat y$ and the observed next latent $y$:\par\smallskip
\centerline{$z_s=(1-s)y+s\hat y,\qquad \partial_s z_s=r.$}\smallskip
The target is $r$ in noise time $s$, or $-r$ in denoising time $\tau$. Training uses a shifted logit-normal draw for $s$.\par\smallskip
\begin{lstlisting}
def sample_level(target):
    logits = torch.randn(
        len(target), device=target.device,
        dtype=torch.float64)
    prob = logits.sigmoid()
    return 2 * prob / (1 + prob)

def phi_loss(psi, phi, ref, state, target,
             cond, phi_text):
    with torch.no_grad():
        pred = propose(psi, ref, state, cond)
        resid = pred - target

    level = sample_level(target)
    mix = level.to(resid).view(-1, 1, 1, 1)
    noisy = target + mix * resid
    vel = phi(ref, noisy, None, None,
              phi_text, timestep=1000 * level)
    return mse_loss(vel.float(), resid.float())
\end{lstlisting}
\smallskip\texttt{phi\_text} is the scene embedding after text dropout. This branch receives no action.\par
\end{tcolorbox}

\vspace{6pt plus 1fill}
\begin{tcolorbox}[nesspanel,title={\nessstage{03}One-step midpoint rollout\hfill$\psi\;\to\;\phi$}]
Start from the proposal and step from $s=0.9$ to $0$. The network uses $1000s$, so the two calls are at $900$ and $450$. Use the midpoint slope to update the original proposal, then feed the corrected latent back to $\psi$.\par\smallskip
\begin{lstlisting}
def midpoint(phi, ref, pred, text):
    def field(latent, tick):
        ticks = latent.new_full(
            (len(latent),), tick,
            dtype=torch.float32)
        return phi(ref, latent, None, None,
                   text, timestep=ticks)

    mid = pred - 0.45 * field(pred, 900)
    return pred - 0.90 * field(mid, 450)

@torch.no_grad()
def rollout(psi, phi, ref, actions,
            modality, text):
    state, frames = ref, [ref]
    for action in actions:
        cond = action[None], [modality], text
        pred = propose(psi, ref, state, cond)
        state = midpoint(phi, ref, pred, text)
        frames.append(state)
    return torch.stack(frames, dim=2)
\end{lstlisting}
\end{tcolorbox}
\par\endgroup

\clearpage
\begin{figure}
    \centering
    \includegraphics[width=\linewidth]{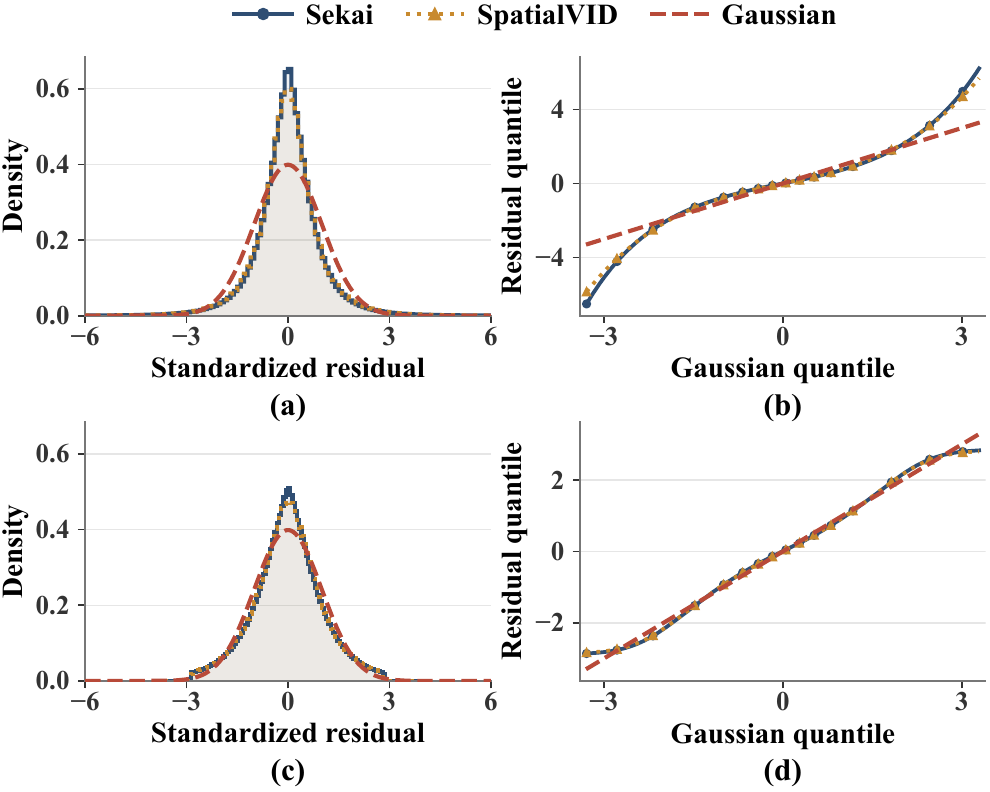}
    \caption{\textbf{The empirical density plot and Q--Q plot of residual.} Element-wise analysis: (a, b) All residuals. We observe a heavy-tailed distribution across all residuals. (c, d) Central $95\%$ residuals. Focusing on the center, we find relatively strong normality. In terms of the overlapping area between the central residual and the standard normal curve in (c), the density overlap rate is 92$\%$; in terms of the average Q--Q quantile deviation in (d), the difference is only 6.2$\%$ of one standard deviation. These indicate the feasibility of applying normality from an engineering perspective.}
    \label{fig:normality of residuals-supp}
\end{figure}
\begin{figure}
    \centering
    \includegraphics[width=\linewidth]{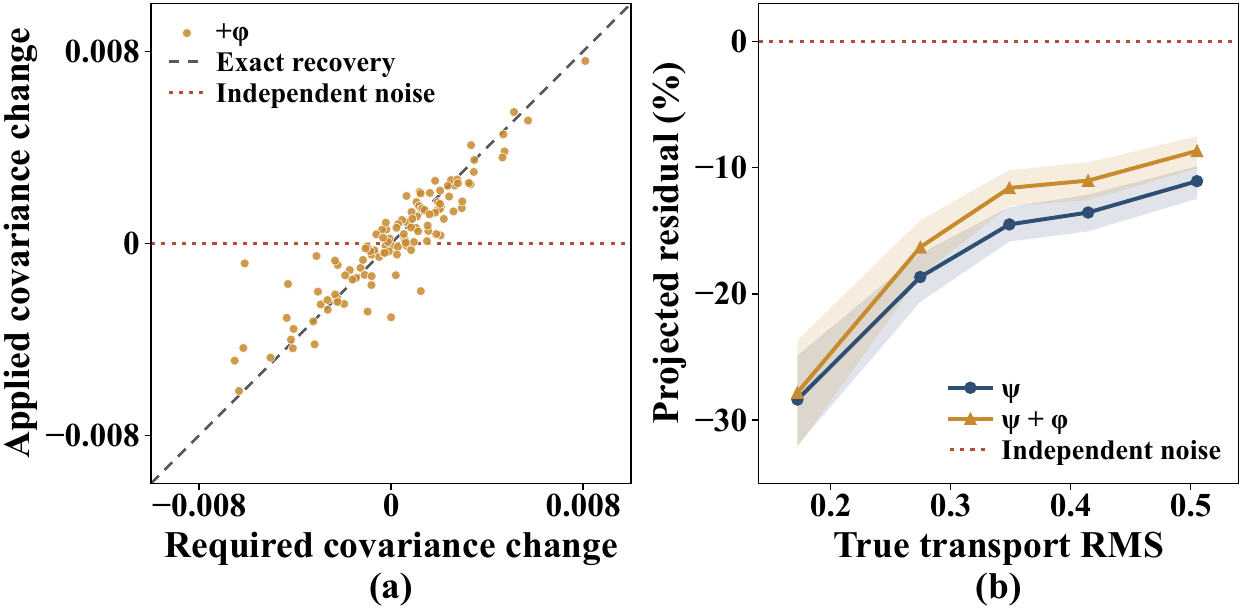}
    \caption{\textbf{Implicit correction of $\psi$ residuals by the $\phi$ model.} (a) Channel-wise analysis: cross-channel covariance of non-conservative transport. The non-conservative transport of the $\psi$ model exhibits errors in cross-channel covariance, and the $\phi$ model reduces the covariance error by $60.3\%$. Using the noise calibrated by a global MLE $T$ cannot reduce this error. (b)Vector-wise analysis: projection onto the true transport direction. The $\psi$ model tends to underestimate the transport distance, whereas the $\phi$ model compensates for $17.4\%$ of the under-transport. Using the noise calibrated by a global MLE $T$ cannot compensate for the transport.}
    \label{fig:2-normality of residuals-supp}
\end{figure}
\section{Further Exploration}
\label{sec: further exploration-supp}
\subsection{Normality of Residuals}
As we discussed in \cref{sec: method}, the strategy for introducing the stochastic term required in the \method dynamics into the $\phi$ training is to utilize the $\psi$ residual. Therefore, in this section, we discuss the normality of this residual.

First, from a theoretical perspective, prior to the first-stage training, when formulating the $\psi$ model, we have already modeled the residual of $\psi$ as small Gaussian noise. During training, as shown in \cref{eq: NessFlow transport,eq: Non-conservative transport,eq: Non-conservative term distribution}, we optimize the model using maximum likelihood estimation with this as the objective. Then, across the $\phi$ training and inference stages, this assumption remains consistent. Meanwhile, when using the MSE loss function, it is also a widely and implicitly accepted assumption that the error follows a Gaussian distribution. Of course, we understand that using MSE does not mean this assumption must be made; therefore, we conducted further experimental exploration.

Secondly, we conduct experiments and observe at three different levels. In the element-wise case, as shown in \cref{fig: qq_frame_rate}(a) and \cref{fig:normality of residuals-supp}, we take the value of each dimension from 2,305 latent-space $\psi$ residuals as an element, obtaining 230,131,200 elements in total. To analyze normality, we first perform a standardization: standardizing all elements using the same $\mu$ and $\sigma$ for each dataset. This standardization does not affect whether the distribution is normal, and only affects its scale and spatial location. As shown in (a,b), overall, on the one hand, we can observe a relatively obvious heavy-tailed distribution. At the same time, subfigure (b) also shows consistency with the standard normal distribution near the center. Therefore, we further focus on the central $95.45\%$ of the residual elements and find relatively strong normality: (c) In terms of the overlapping area between the central residual and the standard normal curve, the density overlap rate is 92 $\%$. (d)In terms of the average Q--Q quantile deviation in (d), the difference is only 6.2$\%$ of one standard deviation. These indicate the feasibility of applying normality from an engineering perspective.

Furthermore, normality involves not only the factors such as density and proportion shown in \cref{fig:normality of residuals-supp}, but also factors such as covariance, which connects to another engineering question: \emph{why not first calibrate the noise scale by the estimated dynamical temperature $T$ and then learn by denoising it, rather than through the sequential training of $\psi$--$\phi$?} Here, we elevate the scale of observation from element to channel and the entire vector to empirically demonstrate the \emph{implicit correction} of $\phi$ on the $\psi$ residual.

In the channel-wise case, as shown in \cref{fig:2-normality of residuals-supp}(a), $\phi$ corrects the covariance error. We analyze 2,305 ground-truth non-conservative transport and the corresponding transport predicted by $\psi$, where the horizontal axis is (ground-truth transport covariance $-$ $\psi$-predicted transport covariance),  and the vertical axis is ($\phi$-corrected transport covariance $-$ $\psi$-predicted transport covariance). $\phi$ reduces the covariance error by $60.3\%$. Using the noise calibrated by a global MLE $T$ cannot reduce this error.

In vector-wise, as shown in \cref{fig:2-normality of residuals-supp}(b), $\psi$ tends to underestimate the transport distance and $\phi$ compensates. We sort the 2,305 ground-truth non-conservative transports by magnitude and divide them into 5 groups, where the points in the figure represent the median and the shading denotes the 95$\%$ confidence interval. The confidence interval is estimated as follows:
\begin{enumerate}
    \item The 2,305 latent transports come from 95 source videos.
    \item In each round, we sample 95 videos with replacement. Each time we select a video, we include all its transports and keep each one in its original group.
    \item For each of the five groups, we use the selected transports to compute the projected residual for $\psi$ and $\psi+\phi$.
    \item We repeat this procedure 10,000 times,  sort the results, and take the 2.5th percentile as the lower bound and the 97.5th percentile as the upper bound.
\end{enumerate} 
The $\phi$ model compensates for $17.4\%$ of the under-transport (on average across all points). Using the noise calibrated by a global MLE $T$ cannot compensate for the transport.

In general, we empirically demonstrate the engineering feasibility and effectiveness of normality use in $\psi$--$\phi$ sequential training via 3 levels: element, channel, and vector. 

\subsection{$\Delta t$ and Physical Frame Rate}
As shown in \cref{fig: qq_frame_rate}(b), we show how the dynamical $\Delta t$ varies with the frame rate. The specific procedure is
\begin{enumerate}
    \item Randomly sample 4,096 current-to-next latent frame transport samples.
    \item Perform generation using the $\psi$ model. 
    \item Compute the global dynamical temperature $\hat{T}$ using the physical time interval of latent frame $\delta$:
\end{enumerate}

\begin{equation}
    \widehat{T}=\frac{1}{4096}\sum_{i=1}^{4096}\frac{\mathrm{MSE}_i}{2\delta}\approx 0.0570.
\end{equation}

Then we follow the procedure below:
\begin{enumerate}
    \item Randomly select 128 videos, each fixed to 4 seconds.
    \item For all poses, first convert them to the c2w OpenCV convention, then apply linear interpolation to the translations and spherical linear interpolation (SLERP) to the rotations, so that each frame has a c2w camera pose.
    \item Sample frames from each 4-second video according to the target frame rate $f$, and compute the actions using the coordinates obtained in the last step:
\end{enumerate}

\begin{equation}
    \widehat{\Delta t}(f)=\frac{\mathrm{MSE}_i}{2\widehat{T}}.
\end{equation}

\begin{figure}
    \centering
    \includegraphics[width=\linewidth]{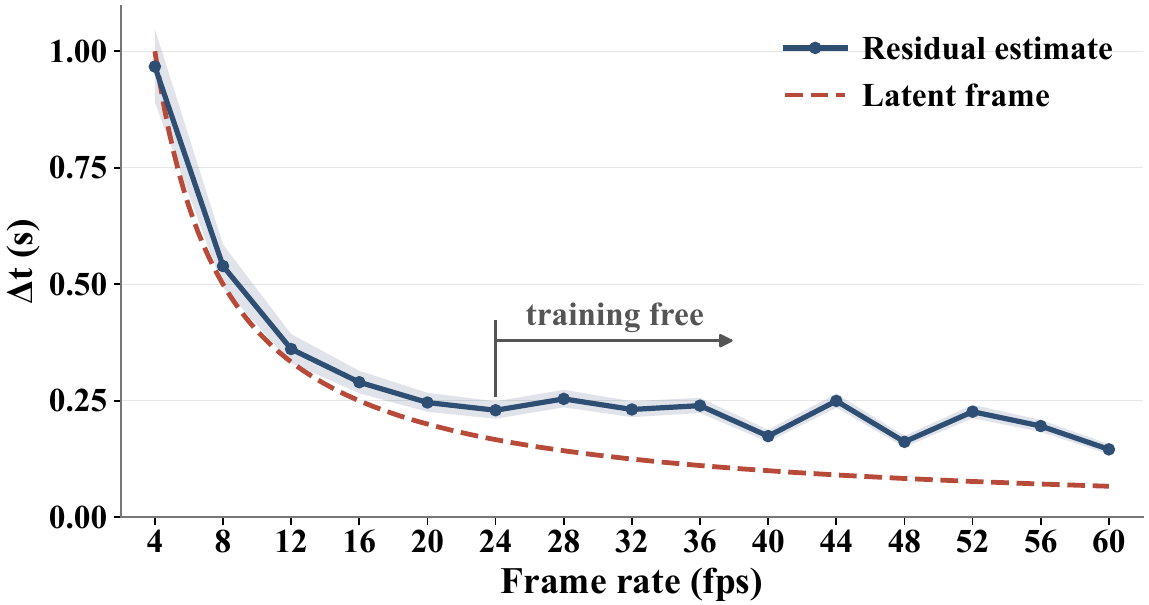}
    \caption{\textbf{$\Delta t$ versus fps.} Estimated $\Delta t$ using global MLE T. The dashed curve shows the physical interval; shading denotes the 95$\%$ confidence interval. The dynamics $\Delta t$ steadily decreases in the training-included scope, maintaining the overall decreasing trend but fluctuating in the training-free scope. The aligned trend echoes the philosophy: data scaling for asymptotic matching.}
    \label{fig:frame-rate-supp}
\end{figure}
The confidence interval is estimated as follows:
\begin{enumerate}
    \item 4,096 latent transports belong to 3,731 source videos.
    \item In each round, we sample 3731 times with replacement and compute the temperature using the obtained latents.
    \item Using the same 128 test videos, we sample 128 times with replacement and compute their $\Delta t$.
    \item We repeat this procedure 4,000 times, sort the results, and take the 2.5th percentile as the lower bound and the 97.5th percentile as the upper bound.
\end{enumerate}

As shown in \cref{fig:frame-rate-supp}, we present different cases across a wider range of frame rates in the SpatialVID dataset. We further observe that below 24 fps, the dynamics $\Delta t$ steadily decreases, whereas above 24 fps, the dynamics $\Delta t$ maintain the overall decreasing trend but exhibit fluctuations. From the perspective of the training data, after our preprocessing, SpatialVID's frame rates are uniformly below 24 fps; therefore, this actually demonstrates a training-free extrapolation effect. This also corroborates the idea of NessFlow Matching as a training method: $\Delta t$ is the scale of the single-step error upper bound, and to scale down the error upper bound, a better approach is to scale up data during actual training, introducing video data with higher frame rates.

\subsection{Effective Energy}
As shown in \cref{eq: ness distribution},  the $G(x)$ is the effective energy. When we consider a real distribution, there actually exists an unknown original energy $G_{\mathrm{orig}}(x)$ and an unknown original temperature $T_{\mathrm{orig}}$. To develop a tractable data dynamics, we model the dynamical temperature $T$:
\begin{equation}
\frac{G_{\mathrm{orig}}(x)}{T_{\mathrm{orig}}}=\frac{G_{\mathrm{orig}}(x) \cdot T}{T_{\mathrm{orig}}\cdot T},
    \label{eq: effeective ness distribution}
\end{equation}
\begin{equation}
 G(x) \coloneqq \frac{G_{\mathrm{orig}}(x) \cdot T}{T_{\mathrm{orig}}} \implies \frac{G_{\mathrm{orig}}(x)}{T_{\mathrm{orig}}} \equiv \frac{G(x)}{T}.
    \label{eq: effective G}
\end{equation}

\subsection{Stationary Trajectory Conditions}
\label{sec:traj_non_con_dist}
In \cref{sec: method}, we utilize a prior that video modality data induce a distribution-preserving and non-conservative flow. Our exploration suggests that it can be realized theoretically through data scaling. More specifically, by improving video trajectory structure. In this section, we propose \textbf{Stationary Trajectory Conditions (STC)}, briefly bridging microscopic discrete video frames and the macroscopic continuity equation from the perspective of empirical distribution:
\begin{equation}
    p(x)=\frac{1}{N}\sum_i^N \delta(x-x_i),
\end{equation}
where $\delta(\cdot)$ denotes the Dirac delta distribution. STC shows that under three progressively relaxed conditions (strong, weak, and asymptotic), the video trajectories constitute a distribution-preserving and non-conservative flow. It should be noted that the NessFlow model can be trained under all three STCs. As demonstrated by the results in \cref{sec: distribution preservation along trajectories}, NessFlow has achieved superior performance in distribution preservation. STC is a proposal for further improving NessFlow through data scaling. \emph{Here, our analysis focuses on the ground-truth data used for training.} We begin by clarifying three basic facts about video trajectories:
\begin{enumerate}
    \item With a single video, consecutive frames are sampled at a uniform time interval: $t_i-t_{i-1}=\Delta t$ (a constant).
    \item Each video forms a trajectory whose states all reside on the data distribution: $x_0, x_1,\dots,x_N \sim p_{\mathrm{data}}$.
    \item Video dynamics exhibit rotational components and can form closed loops.
\end{enumerate}
From Fact~3, it follows directly that this flow cannot be induced by a conservative field. Specifically, along any non-stationary closed trajectory loop $\mathcal{C}=\{x_t:t\in[0,L]\}$ ($x_0=x_L$) of duration $L$ governed by the velocity field $v$ ($\mathrm{d}x_t=v(x_t)\mathrm{d}t$), the closed line integral satisfies
\begin{equation}
    \oint_{\mathcal{C}} v(x) \cdot \mathrm{d}x=\int_{0}^{L} \|v(x_t)\|^{2} \mathrm{d}t>0,
\end{equation}
whereas any conservative field $v_{\mathrm{con}}=-\nabla G(x)$ strictly yields $\oint_{\mathcal{C}} v_{\mathrm{con}}(x) \mathrm{d}x=0$. Therefore, the video-induced flow is necessarily non-conservative.

Next, we consider Facts~1 and ~2 to analyze distribution preservation. Along a single $x_0,x_1,\dots, x_N$, each frame $x_i$ acts as a physical particle of equal mass.  Let $p_{\text{curr}}$ and $p_{\text{next}}$ denote the marginal distribution of the current and next states across the $N$ consecutive transports. At any spatial location $x$, advancing all unit particles uniformly forward by one frame (exactly what NessFlow Matching does in the non-conservative branch) causes all intermediate frames $x_1,x_2,\dots,x_{N-1}$ to cancel out pairwise, leaving only the boundary endpoints:
\begin{equation}
    p_{\text{next}}(x)- p_{\text{curr}}(x)=\frac{1}{N}\big(\delta(x-x_N)-\delta(x-x_0)\big).
\end{equation}

Averaging uniformly over transports across all $K$ videos in the dataset (with average transport count $\bar{N}$ and average duration $\bar{L}=\bar{N}\Delta t$) yields the discrete distribution-preservation error:
\begin{equation}
\begin{aligned}
    \underbrace{\frac{p_{\text{next}}(x)-p_{\text{curr}}(x)}{\Delta t}}_{\text{one-step density change} \approx\partial_t p}
    =\frac{1}{\bar{L}}\big(p_{\text{end}}(x)-p_{\text{start}}(x)\big),
\end{aligned}
\end{equation}
where $p_{\text{end}}$ and $p_{\text{start}}$ denote the distributions of the final and initial frames across the dataset, respectively. Comparing this rate with the continuity equation $\partial_t p=-\nabla \cdot \mathbf{J}$ for the data probability flux $\mathbf{J}_{\mathrm{data}}$ in the continuous limit $\Delta t \to 0$:
\begin{equation}
    \nabla \cdot \mathbf{J}_{\mathrm{data}}=\frac{1}{\bar{L}}\big(p_{\text{start}}(x)-p_{\text{end}}(x)\big).
\end{equation}

Intuitively, consider a small spatial region around $x$. The net mass change within it is determined by the total number of particles entering and leaving it across all trajectories: whenever a trajectory passes through the region, there is no net change; a change occurs when a trajectory originates inside and exits, or enters and terminates inside it.

This identity naturally yields three data-scaling conditions under which $\nabla\cdot \mathbf{J}_{\mathrm{data}}=0$ holds:
\begin{tcolorbox}[
width=\linewidth,
colback=black!2,
colframe=black!35,
boxrule=0.5pt,
arc=1mm,
boxsep=0pt,
left=6pt, right=6pt,
top=7pt,bottom=7pt,
before skip=10pt,
after skip=10pt
]
\noindent \textbf{Stationary Trajectory Conditions} 
\setlength{\abovedisplayskip}{7pt}
\setlength{\abovedisplayshortskip}{7pt}
\setlength{\belowdisplayskip}{0pt}
\setlength{\belowdisplayshortskip}{0pt}
\begin{itemize}
    \item \emph{Strong condition: Loop videos.} The initial and final frames of every video coincide: $x_0=x_N$.
    \item \emph{Weak condition: Boundary balance.} Individual trajectories need not be closed as long as the start and end distributions match $p_{\text{end}}=p_{\text{start}}$.
    \item \emph{Asymptotic condition: Long-horizon videos.} Even when $p_{\text{end}}\neq p_{\text{start}}$, scaling up the video duration such that $\frac{1}{\bar{L}}\to 0$ suppresses the divergence error.
\end{itemize}
\end{tcolorbox}

To explore what conditions our current data trajectories are in, we analyze the latent-space trajectories compressed by Wan2.1-T2V-1.3B~\citep{wan2.1} and corresponding pixel trajectories from two perspectives: training-based classifiers and training-free Maximum Mean Discrepancy (MMD). Classifiers can qualitatively capture distributional feature differences well, whereas MMD can effectively quantify distributional distance. For the training-based classifier approach, the objective is to perform binary classification on $x_i$ and $x_N$, where $x_i$ is labeled as 0 and $x_N$ is labeled as 1. We randomly select 20K videos and split them into training, validation and test sets of 14K / 3K / 3K. Ten classifiers respectively compare the distributional differences between the 1st, 2nd, 4th, 8th and 16th latents and final latent, as well as between the corresponding 1, 2, 10, 26 and 58 and the final pixel frame, with each trained from scratch for 5 epochs. Each classifier consists of 2 Transformer layers; the output tokens are averaged and passed through a linear combined sigmoid layer to output the predicted binary classification logit. The network layer architecture is similar to our Gated FFN as shown in \cref{sec: method}, specifically as follows:
\begin{equation}
\begin{aligned}
h&=x_{\text{in}}+\operatorname{Attn}_{\operatorname{2D~RoPE}}(\operatorname{RMSNorm}(x_{\text{in}})),\\
 x_{\text{out}}&=h+g_{\mathrm{ffn}}\odot \operatorname{SwiGLU}\left(\operatorname{RMSNorm}(h) \right).
\end{aligned}
\end{equation}
For the training-free MMD method, we first compute one bandwidth $\sigma$ each for the pixel-space and latent-space. Specifically, we sample 1,024 trajectories without replacement in the training set.
\begin{figure}
    \centering
    \includegraphics[width=\linewidth]{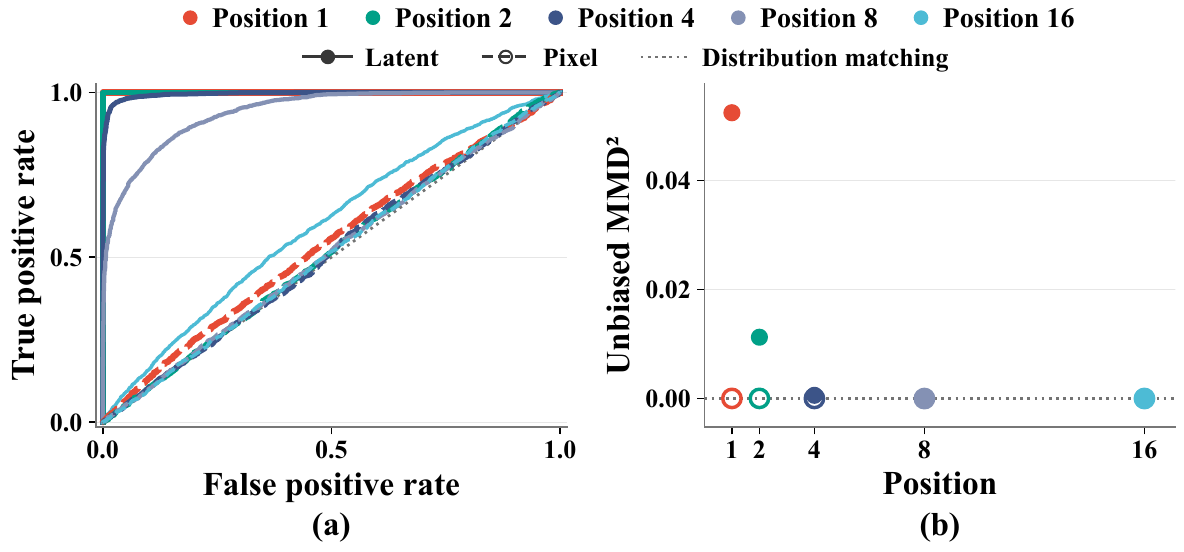}
    \caption{\textbf{Ground-truth distribution analysis of $p_i$ versus $p_{\text{end}}$ in trajectories via classifiers and MMD.} From the 1st to the 16th latent, (a) AUC decreases from 1.00 to 0.59 and (b) MMD drops from 0.052 to 1.9e-5. In contrast, 1st pixel frames already yield an AUC of 0.54 and an MMD of 1.6e-5, indicating closely matched raw data distributions with $p_{\text{start}}\approx p_{\text{end}}$. Notably, the distributions $p_i$ formed by the particles at the $i$-th position on the trajectories are all subdistributions of the marginal distribution $p_{\mathrm{data}}$.}
    \label{fig:classifier_mmd}
     \vspace{-10pt}
\end{figure}
For each trajectory, we randomly select one position from 1 final and 5 comparison positions. Let $u_i^{(s)}$ denote the flattened vector, where the pixel and latent values $I$ are normalized by $I/127.5-1$ and Wan2.1, respectively. The squared bandwidth is taken as the median of the 523,776 squared Euclidean distances:
\begin{equation}
    \sigma^2_s=\underset{1 \leq i<j\leq1024}{\operatorname{median}}\left\|u_i^{(s)}- u_j^{(s)}\right\|_2^2, ~ s \in \{\mathrm{pixel},\mathrm{latent} \},
\end{equation}
where $\sigma_{\mathrm{pixel}}=769.6$ and  $\sigma_{\mathrm{latent}}=331.4$. Then we have the Gaussian kernel as
\begin{equation}
    k_s(a,b)=\exp\!\left(-\frac{\|a-b\|_2^2}{2\sigma^2_s} \right).
\end{equation}
We compute the Unbiased $\mathrm{MMD}^2$ on the test set:
\begin{equation}
\begin{aligned}
    \widehat{\mathrm{MMD}^2}(s,t)&=\frac{1}{n(n-1)}\sum_{\substack{1\leq i,j\leq n\\i\neq j}}\Bigl[ k_s(x_i,x_j)+k_s(y_i,y_j)\\
    &- k_s(x_i,y_j)-k_s(y_i,x_j)\Bigr], \quad n=3000,
\end{aligned}
\end{equation}
\noindent where t is the comparison position, $x_i$ is the vector of the i-th trajectory at this position, and $y_i$ is the end vector.

As shown in \cref{fig:classifier_mmd}, the dashed line represents the theoretical case where the distributions of the compared position and the trajectory endpoint are identical ($p_{\text{position}}=p_{\text{end}}$). The 10 different receiver operating characteristic (ROC) curves determined by the classifiers are shown in the subfigure (a); a larger area under the curve (AUC) indicates that the classifier can more clearly separate the two distributions. The 10 different MMDs are shown in subfigure (b); the farther an MMD point is from the dashed line, the greater the distance between the two distributions.

\begin{table}[t]
\caption{\textbf{Temporal compression ablation study.} All variants are trained for 260K optimization steps. $x\times$ denotes the temporal compression factor. No causality in $1\times$. AVS denotes the average of the VBench scores (SC, BC, MS, AQ, and IQ) shown in \cref{tab: Quantitative comparison of visual and perceptual quality across different methods on Sekai and SpatialVID}. Better results within each group are in \textbf{bold}. The results show that causal temporal compression has no significant degradation on the ground truth, whereas it considerably benefits \method.}
     \label{tab: temporal compression ablation study-supp}
    \centering
    \setlength{\tabcolsep}{4.4pt} 
    \renewcommand{\arraystretch}{1.15}
    \begin{NiceTabular}{lcccc}
    \toprule
    Method &RotErr$\downarrow$&TransErr$\downarrow$&C-FID$\downarrow$&AVS$\uparrow$\\
    \midrule
    GT Recon 1$\times$  &0.275&\textbf{0.125} &\textbf{0.783}&\textbf{0.825}\\
    GT Recon 4$\times$  &\textbf{0.264}&0.142 &1.111&0.824\\
\midrule
 \method $\psi$~1$\times$&1.087&1.007&101.007&0.727\\
 \method $\psi$~4$\times$&\textbf{0.678}&\textbf{0.232} &\textbf{69.288}&\textbf{0.776}\\
 \bottomrule
    \end{NiceTabular}
    \vspace{-6pt}
\end{table}

We observe: under current conditions in the latent space, the distribution of the first latent differs substantially from that of the final latent. As the position advances, the latent discrepancy improves; MMD behaves similarly. In contrast, the distributional discrepancy in pixel space is better at the very beginning. This is because the compression in Wan2.1-T2V-1.3B is causal temporal: the encoder directly uses the cache of the preceding 2 pixel frames, while the decoder directly uses the cache of the preceding 2 latent frames. However, the first frame's encoding operates under a cold start, where no latents are available when encoding its latent vector. This imbalance caused by the cold start is then propagated to subsequent latents via the cache and gradually diluted over long chains. Meanwhile, pixel frames are in a state of relatively matched subdistributions ($p_{\text{start}}\approx p_{\text{end}}$).

Therefore, the raw video data approximately satisfies weak STC, inducing a distribution-preserving and non-conservative flow. However, Wan2.1 VAE degrades the stationarity to asymptotic STC, limiting further gains with the same data and VAE to raising the upper bound of the used latents (each video truncated to 32; see \cref{sec:datasets}). 

STC indicates future directions for improvement: using data with stronger STC or optimizing data within the current STC. Reviewing our extensive experiments, we demonstrate that \method achieves the SOTA efficiency with competitive trajectory fidelity and visual quality, as well as superior distribution preservation from multiple perspectives. For future work, we note that the cold-start approach degrades subdistribution matching in \method, yet causal temporal compression still offers numerous benefits, such as severalfold efficiency gains and improved trajectory completeness as Markov chains. As shown in \cref{tab: temporal compression ablation study-supp}, causal temporal compression causes no significant degradation in ground truth, whereas it considerably benefits \method. That is why we choose $4\times$ compression in engineering. These point to a direction for future work: maintaining the causal temporal compression while scaling the data trajectory toward the weak and even strong STC.

\end{document}